\pdfoutput=1
\documentclass[11pt,letterpaper]{article}
\usepackage[margin=1in]{geometry}

\usepackage{amsmath}
\usepackage[charter]{mathdesign}
\usepackage[T1]{fontenc}
\usepackage{microtype}

\usepackage{xspace}
\usepackage[dvipsnames]{xcolor}
\usepackage{graphicx}
\usepackage{booktabs}
\usepackage[numbers,sort&compress]{natbib}
\usepackage[font=small,labelfont=bf,labelsep=colon]{caption}
\usepackage[font=footnotesize,skip=3pt,subrefformat=parens]{subcaption}
\usepackage[hyphens]{url}
\usepackage[shortlabels,inline]{enumitem}
\setlist[itemize]{noitemsep,leftmargin=*,topsep=2pt}
\setlist[enumerate]{noitemsep,leftmargin=*,topsep=2pt}
\usepackage[most]{tcolorbox}

\newcommand{\ours}{ExoDyn\xspace}
\newcommand{\appref}[1]{Appendix~\ref{#1}}
\DeclareRobustCommand{\websec}[2]{\href{https://exodyn-robot.github.io/\##1}{#2}}

\definecolor{linkteal}{rgb}{0,0.3,0.3}
\definecolor{titlebg}{rgb}{0.96,0.96,0.99}
\usepackage[breaklinks,colorlinks,allcolors=linkteal]{hyperref}
\usepackage[capitalize,nameinlink]{cleveref}
\crefname{section}{Section}{Sections}
\crefname{figure}{Fig.}{Figs.}
\crefname{table}{Table}{Tables}
\makeatletter\providecommand{\@LN}[2]{}\makeatother

\newcommand{\papertitle}{Hyper-Dynamic Robot Manipulation}
\title{\papertitle}
\hypersetup{pdftitle={\papertitle}, pdfauthor={Zhenyang Feng, Jimin Heo, Erik B. Sudderth, Unnat Jain}}

\newtcolorbox{titlebox}{enhanced, colback=titlebg, colframe=black!25, boxrule=0.5pt, arc=4pt,
  left=14pt, right=14pt, top=14pt, bottom=10pt}
\renewenvironment{abstract}{\begin{center}\textbf{Abstract}\end{center}\vspace{-0.6em}\begin{quotation}}{\end{quotation}}

\begin{document}

\thispagestyle{plain}
\begin{titlebox}
  {\raggedright\LARGE\bfseries \papertitle\par}
  \vspace{1.1em}
  Zhenyang Feng\quad Jimin Heo\quad Erik B. Sudderth\quad Unnat Jain\par
  \vspace{0.5em}
  {\small University of California, Irvine\par}
\vspace{0.3em}
{\small \textbf{Project webpage:} \url{https://exodyn-robot.github.io/}\par}
  \vspace{0.6em}
  {\color{black!25}\rule{\linewidth}{0.4pt}}\par
  \vspace{0.6em}
  {\centering
\includegraphics[width=\linewidth]{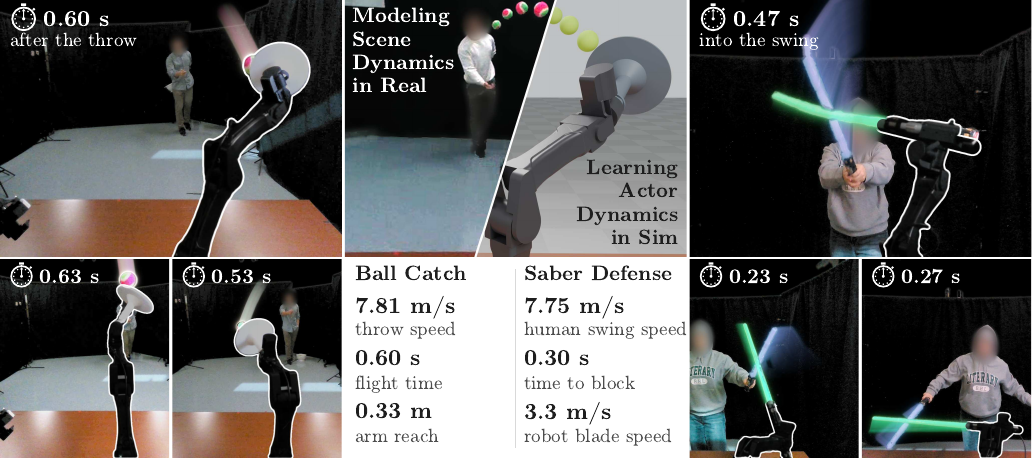}\par}
\captionsetup{hypcap=false}
\captionof{figure}{
\textbf{\ours in action at hyper-dynamic tasks.} \ours catches a ball $0.6s$ after it leaves the thrower's hand and blocks a lightsaber swung at $7.8m/s$, without a single demonstration teleoperated by a human expert.
It learns how the ball and the lightsaber move from robot-free recordings, then learns to act upon it with reinforcement learning in simulation (center).
}
\captionsetup{hypcap=true}
\label{fig:teaser}%

\end{titlebox}

\begin{abstract}
Humans learn reactive skills like catching a ball in two parts: they first learn how a thrown ball flies, then practice moving their own hands to meet it. Getting robots to succeed at these tasks requires a similar process. However, manipulation is usually trained as one visuo-motor skill, by imitating demonstrations teleoperated by human experts. In hyper-dynamic tasks, the object moves at several meters per second, and the robot has a fraction of a second to react. A human expert teleoperating the robot cannot keep up, and the demonstrations miss much of the skill. We instead decouple visuo-motor learning, as people do. Until contact, the object's motion does not depend on the robot, so the robot learns these scene dynamics by watching. The robot then learns its actor dynamics by practice, with reinforcement learning in a physics simulator. Without demonstrations teleoperated by a human expert, our \ours policy catches $65\%$ of balls thrown from $6$ meters away, blocks $80\%$ of lightsaber swings, and completes $94\%$ of handovers from a walking person, achieving better-than-teleoperation quality success. Vision-language-action models fall far behind on all three skills, and baseline RL policies trained on hand-designed physical parameters catch less than half as many balls. 
\par\vspace{0.5em}\noindent\textbf{Project webpage:} \url{https://exodyn-robot.github.io/}
\end{abstract}

\section{Introduction}
\label{sec:intro}

Someone throws a ball from $6$ meters away, and two-thirds of a second later the ball is stuck to the Velcro plate or rolling on the floor.
In that window, the robot arm has to find the ball in the camera image and drive six joints so the plate is already waiting, facing the right way. The same clock runs when a partner plays a lightsaber toward the robot, or walks a bottle past the gripper: the environment is already moving, and the robot has a fraction of a second to meet that motion.
Figure~\ref{fig:teaser} shows those skills, with no demonstration: a catch in $0.60s$ at $7.8m/s$, a lightsaber blocked at $7.8m/s$ $0.30$ second after the start of a swing.
We call this \emph{hyper-dynamic robot manipulation}: the object is already moving at several meters per second, and the robot arm has only a fraction of a second to intercept it, far from the pick-and-place on a tabletop that visuo-motor policies are usually asked to do.
The learned policies that lead manipulation today still miss the catch and the parry.

The standard recipe teaches those policies as one visuo-motor piece, by imitating a human expert who teleoperates the robot.
\textbf{We instead propose to decouple visuo-motor learning: scene dynamics from robot-free recordings, actor dynamics in physics, coupled through the object's motion.}
That split is possible because until contact the environment's motion evolves independently of the robot's actions: the motion is \emph{exogenous}~\cite{boutilier1999decision}.
Once a ball leaves the thrower's hand, nothing the robot does changes its flight.
A lightsaber or a bottle stays in the person's hand, so we mask or blindfold the person, and its motion then does not depend on the robot either.
We record these object motions with robot's own camera while the robot powered off: about five minutes of motion for ball, lightsaber, and bottle.
We train a motion diffusion model on those recordings to learn \emph{scene dynamics}, a distribution over \emph{intended motion}, the path the object would take if the robot were not there, and we draw as many new motions as reinforcement learning asks for.
We call the remaining half \emph{actor dynamics}, how the robot should move to react to the object motion, and we learn actor dynamics in physics simulation.
Visual learning of the scene then needs a camera and no robot; motor learning needs a simulator and no demonstrator.
We call the method \ours: exogenous scene dynamics from those recordings, actor dynamics in physics.

In simulation we drive the object along each generated motion: until contact the object tracks its intended path, and at contact we let physics take over, so a caught ball stays on the plate and a parried saber slides along the blade.
We train a learned policy with reinforcement learning against the generated motions, following the path locomotion took when no one could demonstrate a gait~\cite{lee2020learning,kumar2021rma,rudin2022learning,miki2022learning}.
Because the learned policy reads only a short history of detections, we copy our \ours policy onto the robot arm, put the onboard detector in front, and freeze it.

We investigate this split without any demonstration teleoperated by a human expert.
Our \ours policy catches $65\%$ of throws, blocks $80\%$ of saber swings, and completes $94\%$ of bottle handovers.
The learned policy achieves consistent successes across different ball and saber speeds, and discovers behavior we never taught: angling the plate into fast throws, correcting reach mid-flight as new detections arrive.

Those results sit on two failures of the usual teachers.
First, imitation falls short in two ways: the human expert teleoperating the robot cannot demonstrate the hardest throws, and the models trained on those demonstrations catch less than half as many balls as the human expert.
Teleoperated by a human expert, the robot succeeds on $38\%$ of throws on Ball Catch, and only $3$ are caught out of $21$ challenging high throws, where \ours catches $33$ of $38$; earlier catching work reports the same failure~\cite{shukla2026catchitall,zhao2026telecatch}.
Vision-language-action models trained on those demonstrations~\cite{intelligence2025pi05,feng2026tempo} reach at most $16\%$.
Second, simulation often fails when it has to invent how a person throws or swings.
Domain randomization and physical parameter identification~\cite{tobin2017domain,peng2018sim,wang2026phys2real} bring the simulated robot, sensors, and contact closer to the real world, but neither models how a person moves the object.
A policy trained on hand-set throws catches only $29\%$ of real throws, and adding an identified physical parameter does not help.
A policy trained on hand-set lightsaber swings blocks only $2\%$ of real attacks.

In summary, we propose, build, and demonstrate this decoupling of visuo-motor learning.
(1) We propose to learn how the object moves separately from how the robot moves: the first from recordings of the object while the robot is powered off, the second with reinforcement learning in simulation. This works because, until contact, the object's motion does not depend on the robot.
(2) We build \ours: a diffusion model trained on the recordings generates new object motion, the simulator moves the object along it until contact and then lets physics take over, and a policy trained there with reinforcement learning is deployed in the real world without fine-tuning or demonstrations teleoperated by a human expert.
(3) We evaluate \ours in the real world on Ball Catch, Saber Defense, and Bottle Handover. It outperforms every imitation and sim-to-real baseline on all three tasks, and succeeds more often than a human expert teleoperating the robot on Ball Catch and Saber Defense.

\section{Related Work}
\label{sec:related}

\paragraph{Learning reactive manipulation from demonstrations.}
Vision-language-action models~\cite{black2024pi0,intelligence2025pi05,liu2024rdt,wang2025vlaadapter,dalal2026generalizable} learn manipulation by imitating demonstrations teleoperated by human experts~\cite{wu2023gello,cheng2024opentv,song2026glide}.
A growing line of work carries them to moving environment.
Real-time chunking~\cite{black2025rtc}, DynamicVLA~\cite{xie2026dynamicvla}, VLASH~\cite{tang2025vlash}, and F2F-AP~\cite{wei2026f2f} hide the inference latency with asynchronous inference, and ReflexVLA~\cite{chen2026reflexvla} and TEMPO~\cite{feng2026tempo} bring temporal contexts to help motion understanding.
These methods treat the problem as one of inference speed or representational, and they still learn by imitating demonstrations.
Prior work has found that fast dynamic tasks, such as catching~\cite{shukla2026catchitall,zhao2026telecatch} and manipulating moving objects~\cite{xie2026dynamicvla,fang2026domino}, are hard to teleoperate: the operator reacts too slowly~\cite{xie2026dynamicvla,fang2026domino}, or misjudges timing and pose ~\cite{zhao2026telecatch}.
In catching, teleoperators succeed on 3 of 44 tosses~\cite{shukla2026catchitall} and on 35.3\% of catches with a data glove and a simulated hand~\cite{zhao2026telecatch}.
Other work generates the demonstrations automatically, with scripted or planning-based demonstrators~\cite{xie2026dynamicvla,fang2026domino,chen2026reflexvla} or with reinforcement learning policies~\cite{chen2026reflexvla,zhao2026telecatch}.
There, the demonstrator is only a teacher, and the deployed policy still learns by imitating its demonstrations.
We study both kinds of demonstrations for catching, and \ours learns the skill without them.

\paragraph{Sim-to-real reinforcement learning for agile skills.}
Reinforcement learning in simulation has given robots agile skills that are hard to demonstrate, from legged locomotion on rough terrain~\cite{lee2020learning,rudin2022learning,miki2022learning,agarwal2023legged} to catching with arms, hands, and humanoids~\cite{abeyruwan2023agile,zhang2024catchit,kim2026pixel2catch,ren2026reactive,jia2026reflex,shukla2026catchitall}.
These skills transfer only as far as the simulator matches the real world.
On the robot's side, domain randomization~\cite{tobin2017domain,peng2018sim}, online adaptation~\cite{lee2020learning,kumar2021rma,miki2022learning,kumar2022adapting,qi2022hora,fu2022deep}, learned actuator models~\cite{hwangbo2019learning}, and learned corrections to the robot's dynamics~\cite{he2025asap} narrow the gap, and an object's physical parameters can be estimated from interaction~\cite{wang2026phys2real}.
A thrown object is different, because its motion is set by the person throwing, not by physical parameters.
Most catching work therefore samples where the object starts and how fast it moves from hand-set ranges.
In a concurrent preprint, Cl\'eo~\cite{zhang2026cleo} automates this for impressive skills, for example, air hockey: a coding agent builds the simulation from a real observation and widens the ranges during real-world deployments.
Instead of hand-set ranges, we generate object motion with a generative model learned from real recordings, which not only matches real motion more closely but can also simulate more complex motion, such as a person swinging a lightsaber.

\paragraph{Learning scene dynamics.}
Classical catching systems predict the object's flight, with a physical model~\cite{bauml2010kinematically} or with a model learned from recorded throws~\cite{kim2014catching}, and move the arm to intercept it.
World models instead learn how a whole scene evolves under an agent's actions, and policies are trained inside them~\cite{hafner2023dreamerv3,wu2022daydreamer,zhang2026deva,routray2026vipra,yang2024unisim}.
Because the robot is part of what they predict, they learn from data of the robot acting, and they must also predict its contacts.
\ours learns only the part a physics engine cannot simulate, the environment's own motion, such as a person's throw, and trains the policy against it in simulation.
This motion does not depend on the robot until contact, so it is learned from recordings in which the robot stands still, and the physics engine simulates the robot and the contact.

\section{\ours}
\label{sec:method}

\begin{figure*}[t]
  \centering
  \includegraphics[width=\linewidth]{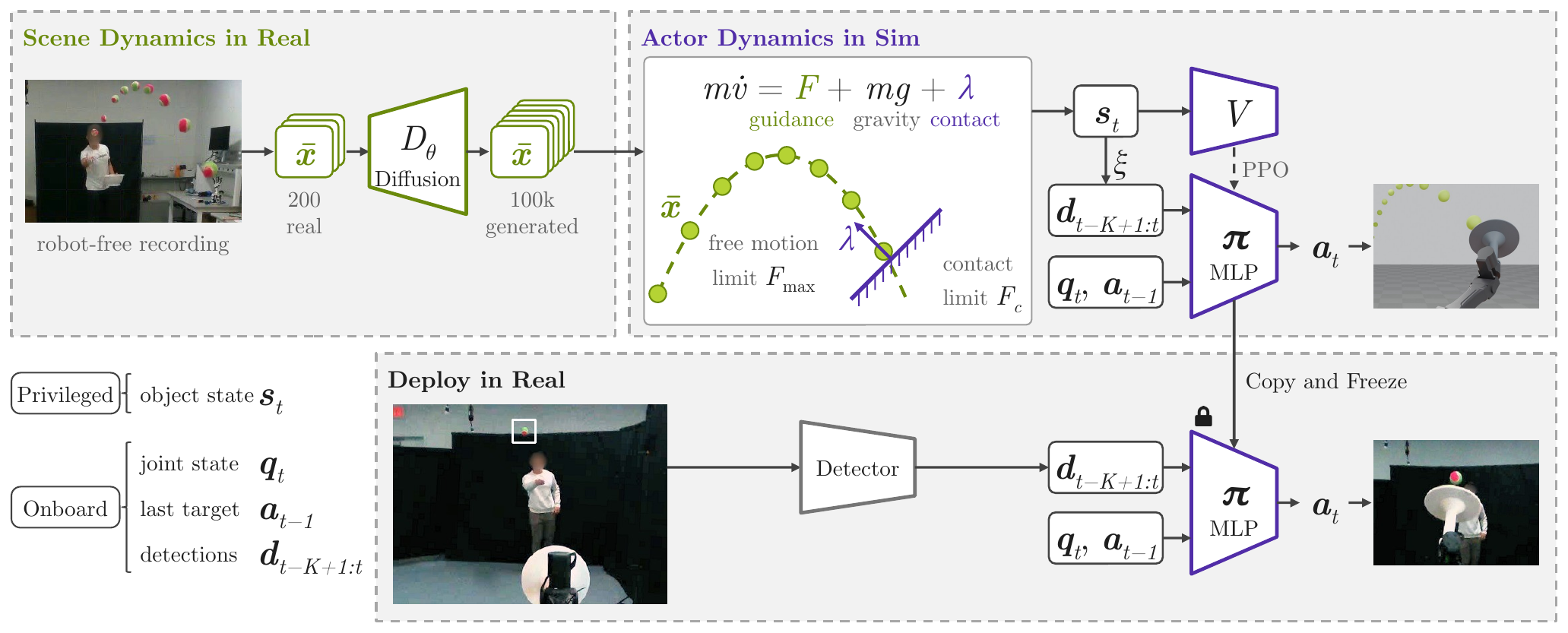}
  \caption{\textbf{Overview of \ours}, shown for Ball Catch. \emph{Scene dynamics in real:} a motion diffusion model $D_\theta$, trained on robot-free recordings of throws, samples new intended motions $\bar{x}$. \emph{Actor dynamics in sim:} a guidance force $F$ makes a simulated ball follow $\bar{x}$, with strength $F_{\max}$ in free motion and $F_c$ on contact, where the contact force $\lambda$ determines the outcome. The actor $\pi$ is trained with reinforcement learning on its joint state $q_t$, its last action $a_{t-1}$, and recent detections $d$ of the object, which $\xi$ produces from the true object state $s_t$. The critic $V$ also sees $s_t$ and is used only in training. \emph{Deploy in real:} the actor is copied to the robot and runs frozen on the detections of the real camera. Please see the \websec{method}{\emph{ExoDyn Methodology}} section of our project webpage for videos of each step.}
  \label{fig:main}
\end{figure*}

\ours learns a reactive skill in two parts that share one variable, the object's \emph{intended motion} $\bar{x}$: the motion the object would follow if the robot were not there.
\emph{Scene dynamics} are the distribution of intended motions. We formulate them as an exogenous process in \cref{sec:method_split} and learn them from robot-free recordings with a motion diffusion model $D_\theta$ in \cref{sec:method_env}.
\emph{Actor dynamics} are how the robot should move in response, and we learn them as an actor $\pi$ with reinforcement learning in a physics simulator.
There, each sampled intended motion guides a physical object and gives way on contact, as described in \cref{sec:method_couple}, and the actor is trained on onboard observations so that it runs in the real world unchanged, as described in \cref{sec:method_actor}.
\Cref{fig:main} shows both parts for Ball Catch.

\subsection{Manipulation under Exogenous Scene Dynamics}
\label{sec:method_split}

We formulate the tasks we study as control under an exogenous process, which gives the factorization that the rest of the method implements.
At time $t$ the robot has joint state $q_t$ and takes an action $a_t$, a joint position target.
The scene contains one moving object with state $s_t$: the position of the ball, or the position and orientation of the lightsaber or the bottle.
The robot does not observe $s_t$. Its policy $\pi(a_t \mid o_t)$, the actor, acts on $o_t = (q_t, a_{t-1}, d_{t-K+1:t})$, where $d_t$ is a noisy and delayed detection of the object's position from the onboard camera, in the robot frame, and $K$ is the length of the detection history.
An episode is a success, $S = 1$, if the task is completed, for example if the ball is caught, and we seek the actor with the highest success rate $J(\pi) = P(S = 1)$.

\noindent\textbf{Exogenous scene dynamics.}
The tasks we study share one property: the object is moved by a source that the robot cannot influence.
A ball in flight is moved by gravity and drag.
A lightsaber or a bottle is moved by a person, and we mask or blindfold that person so that they cannot react to the arm.
We describe this source by the intended motion $\bar{x}_{0:T}$, which has the same form as the object state. The object follows it, $s_t = \bar{x}_t$, until contact, and only contact makes $s_t$ depart from $\bar{x}_t$.
The intended motion is therefore an \emph{exogenous} process~\cite{boutilier1999decision}:
it evolves independently of the robot's actions, and the actions affect only the remaining state,
\begin{equation}
\begin{aligned}
&p\big(\bar{x}_{t+1}, s_{t+1}, q_{t+1} \mid \bar{x}_{0:t}, s_t, q_t, a_t\big) = \\
&\quad \underbrace{p_e\big(\bar{x}_{t+1} \mid \bar{x}_{0:t}\big)}_{\text{scene dynamics}}\;
  \underbrace{p_{\mathrm{phys}}\big(s_{t+1}, q_{t+1} \mid s_t, q_t, a_t, \bar{x}_{0:t+1}\big)}_{\text{physics of robot and contact}}.
\end{aligned}
\label{eq:exo}
\end{equation}
Since $p_e$ does not contain $a_t$, the distribution of intended motions $p_e(\bar{x}_{0:T})$ is the same under every actor, and the success rate is an average over it:
\begin{equation}
J(\pi) = \mathbb{E}_{\bar{x} \sim p_e}\big[g_\pi(\bar{x})\big],
\qquad g_\pi(\bar{x}) = P(S = 1 \mid \bar{x}, \pi),
\label{eq:success}
\end{equation}
where $g_\pi(\bar{x})$ is the probability that the actor succeeds on one intended motion, over the randomness of the physics $p_{\mathrm{phys}}$ and of the detections.

\noindent\textbf{Scene gap and actor gap.}
\Cref{eq:success} has two consequences.
First, $p_e$ can be estimated without any robot data: it is unchanged under the policy that never acts, so recordings of the object with the robot powered off are samples from it.
Second, a simulator can be wrong in only two places.
It replaces $p_e$ by its own motions $\hat{p}_e$ and $g_\pi$ by the actor's success under its own physics and sensing, $\hat{g}_\pi$, so its success rate $\hat{J}(\pi) = \mathbb{E}_{\bar{x} \sim \hat{p}_e}[\hat{g}_\pi(\bar{x})]$ can differ from the real one only through the \emph{scene gap} between $p_e$ and $\hat{p}_e$ and the \emph{actor gap} between $g_\pi$ and $\hat{g}_\pi$; \appref{sec:suppl_bound} bounds the difference by the sum of the two.
Domain randomization~\cite{tobin2017domain} and system identification reduce the actor gap, but leave the scene gap open when object motion is drawn from hand-set ranges.
\ours reduces the scene gap by learning $\hat{p}_e$ from data, which we describe next.

\subsection{Learning Scene Dynamics from Robot-Free Recordings}
\label{sec:method_env}

We fit a generative model $\hat{p}_e$ of intended motion to a few minutes of robot-free recordings $\{\bar{x}^{(i)}\}$, each the trajectory of the object state seen from the robot's own camera while the robot is powered off.
Reinforcement learning runs many more episodes than there are recordings, and $\hat{p}_e$ supplies a new throw or swing in every episode, drawn from the same distribution.
We use a diffusion model instead of a hand-set parametric family of trajectories, the choice we compare against in \cref{sec:experiments}.

We split a motion into segments $\bar{x}^{k}$ of fixed length and model each segment given a context $c^{k}$, the last frames of the motion before it.
A denoiser $D_\theta$, a transformer built on MDM~\cite{ho2020ddpm,tevet2023mdm}, receives a noised segment $\bar{x}^{k}_n$ at diffusion step $n$ and predicts the clean segment $\hat{x}^{k} = D_\theta(\bar{x}^{k}_n, n, c^{k})$.
It is trained with a squared error on the segment plus a weighted squared error on its differences between consecutive time steps.
The second term penalizes frame-to-frame jitter, which the guidance force of \cref{sec:method_couple} would amplify, since that force follows the velocity and acceleration of the sampled motion.
A throw fits in one segment and is sampled with no context.
Longer motions, such as a sequence of lightsaber swings, are sampled autoregressively, each segment conditioned on the end of the previous one, and their context is dropped at random during training so that the same model also generates the first segment.
Sampling from $D_\theta$ defines $\hat{p}_e$, as shown in the top left of \cref{fig:main}.

\subsection{Soft Replay: Grounding Intended Motion in Physics}
\label{sec:method_couple}

Soft replay turns a sampled intended motion $\bar{x} \sim \hat{p}_e$ into a simulated object state $s_t$ that follows $\bar{x}$ while the object is free and responds physically on contact.
It is the simulator's counterpart of $p_{\mathrm{phys}}$ in \cref{eq:exo}, and it lets the actor be trained against the learned scene dynamics.
The simplest alternative is \emph{hard replay}, which sets $s_t = \bar{x}_t$ at every step.
Hard replay is correct only until contact: after it, a blocked lightsaber would pass through the robot's blade and a caught ball would continue through the plate, so the actor would never experience the result of its own contact, and success could not be measured in simulation.
In soft replay the object is a free rigid body of mass $m$ and velocity $v_t$, and the intended motion acts on it only through a bounded \emph{guidance force} $F_t$:
\begin{equation}
m\,\dot{v}_t = \underbrace{F_t}_{\text{guidance}} + \underbrace{m g}_{\text{gravity}} + \underbrace{\lambda_t}_{\text{contact}},
\quad
\|F_t\| \le
\begin{cases}
F_{\max} & \text{free},\\
F_c & \text{in contact}.
\end{cases}
\label{eq:newton}
\end{equation}
$F_t$ is a tracking force: it supplies the acceleration of $\bar{x}_t$ plus a feedback term on the deviation $s_t - \bar{x}_t$, clipped to the bound.
For the lightsaber and the bottle, a torque with the same two bounds turns the object toward the intended orientation.
The contact force $\lambda_t$ is computed by the physics engine.
The bound on $F_t$, the \emph{guidance strength}, sets how much the object can depart from its intended motion, as shown in the top center of \cref{fig:main}.

\noindent\textbf{Free motion.} With a large $F_{\max}$ the object follows $\bar{x}$ closely, so before contact soft replay matches hard replay and the object's motion is a sample from $\hat{p}_e$.

\noindent\textbf{Contact.} When the object touches the robot, the guidance strength drops to $F_c$, the force that the source of the motion can still apply, and $\lambda_t$ determines the outcome.
$F_c = 0$ gives a passive object, and a larger $F_c$ holds the object closer to its intended motion.
Nothing pushes a ball after its release, so for Ball Catch $F_c = 0$ from its first contact with anything: from then on the ball is subject only to gravity and the contact force, which includes the velcro of the catching plate: an adhesion force pulls a touching ball onto the plate, with high sliding and rolling friction, and we identify its hold force and friction by replaying real-world intercepts in simulation.
A person keeps pushing a lightsaber or a bottle, with a strength we do not know, so we sample $F_c$ per episode.
A blocked lightsaber therefore stops at the robot's blade, slides along it once the guidance along the blade exceeds friction, and follows its intended motion again once that motion turns away.
Please see the \websec{contact}{\emph{Soft Replay: Physics-Grounded Motion}} section of our project webpage for a video of a blocked swing in simulation.

\subsection{Learning Actor Dynamics in Simulation}
\label{sec:method_actor}

We train the actor $\pi(a_t \mid o_t)$ with reinforcement learning on soft-replayed samples of $\hat{p}_e$, using only observations that the robot also has in the real world, so that it transfers without further training.
The success rate $J(\pi)$ is a sparse signal, so the actor maximizes a shaped discounted return as a surrogate for it, in expectation over motions $\bar{x} \sim \hat{p}_e$ and randomized parameters $\xi$ of the sensing, the robot, and the contact, including $F_c$.
The reward combines task success with shaping and smoothness terms.
The two expectations address the two gaps: $\hat{p}_e$ supplies the variation in object motion, which is never randomized by hand, and $\xi$ covers the actor gap.
We optimize this objective with PPO~\cite{schulman2017ppo}.

\noindent\textbf{Acting on detections.}
The sensing part of $\xi$ maps $s_t$ to simulated detections $d_t$ with the noise, delay, and missed frames of the real detector, shown as $\xi$ in \cref{fig:main}.
One detection gives the object's position and not its velocity, so the actor receives the last $K$ detections, from which it can infer where the object is heading; there is no separate trajectory predictor.
The critic $V$ is used only to compute the actor's updates and never runs on the robot, so it also receives $s_t$~\cite{pinto2018asymmetric}.
At deployment the actor is copied to the robot and frozen, and the real detector supplies $d_t$ in the same form as the simulated detections, as shown at the bottom of \cref{fig:main}.

Each detection also carries its age and a valid flag, and for the lightsaber it holds both ends of the blade.
The actor is an MLP, and its constraints and randomizations are added in stages; \appref{sec:suppl_impl} lists all settings of the diffusion model, the guidance force, and training.

\section{Experiments \& Analysis}
\label{sec:experiments}

\begin{table}[t]
    \caption{\textbf{Real-world success rate (\%).} \ours outperforms every baseline on all three tasks, and the human expert on Ball Catch and Saber Defense. Overall success rate for ball catch is $0.5\times$ half success + full success.}
  \label{tab:main_results}
  \centering
  \small
  \setlength{\tabcolsep}{4.5pt}
  \newcommand{\tg}[1]{\textcolor{black!55}{#1}}
  \begin{tabular}{@{}l ccc c c@{}}
    \toprule
    & \multicolumn{3}{c}{Ball Catch} & Saber & Bottle \\
    \cmidrule(lr){2-4}
    Method & Half & Full & Overall & Defense & Handover \\
    \midrule
    \tg{Teleoperated by human expert} & \tg{27.0} & \tg{24.0} & \tg{37.5} & \tg{50.0} & \tg{100.0} \\
    \midrule
    $\pi_{0.5}$~\cite{intelligence2025pi05} & 14.0 & 4.0 & 11.0 & 24.3 & 26.0 \\
    $\pi_{0.5}$+obj state~\cite{intelligence2025pi05} & 10.0 & 10.0 & 15.0 & 17.5 & 52.0 \\
    TEMPO~\cite{feng2026tempo} & 8.0 & 12.0 & 16.0 & 16.8 & 74.0 \\
    Dynamics Randomization~\cite{peng2018sim} & 22.0 & 18.0 & 29.0 & 1.9 & 4.0 \\
    Phys2Real~\cite{wang2026phys2real} & 18.0 & 18.0 & 27.0 & 7.6 & 0.0 \\
    \midrule
    \ours (ours) & \textbf{37.0} & \textbf{46.0} & \textbf{64.5} & \textbf{80.1} & \textbf{94.0} \\
    \bottomrule
  \end{tabular}

\end{table}
\begin{figure}[t]
  \begin{minipage}[c]{0.5\linewidth}
    \centering
    \setlength{\tabcolsep}{1pt}
    \begin{tabular}{cc}
      \includegraphics[width=0.49\linewidth]{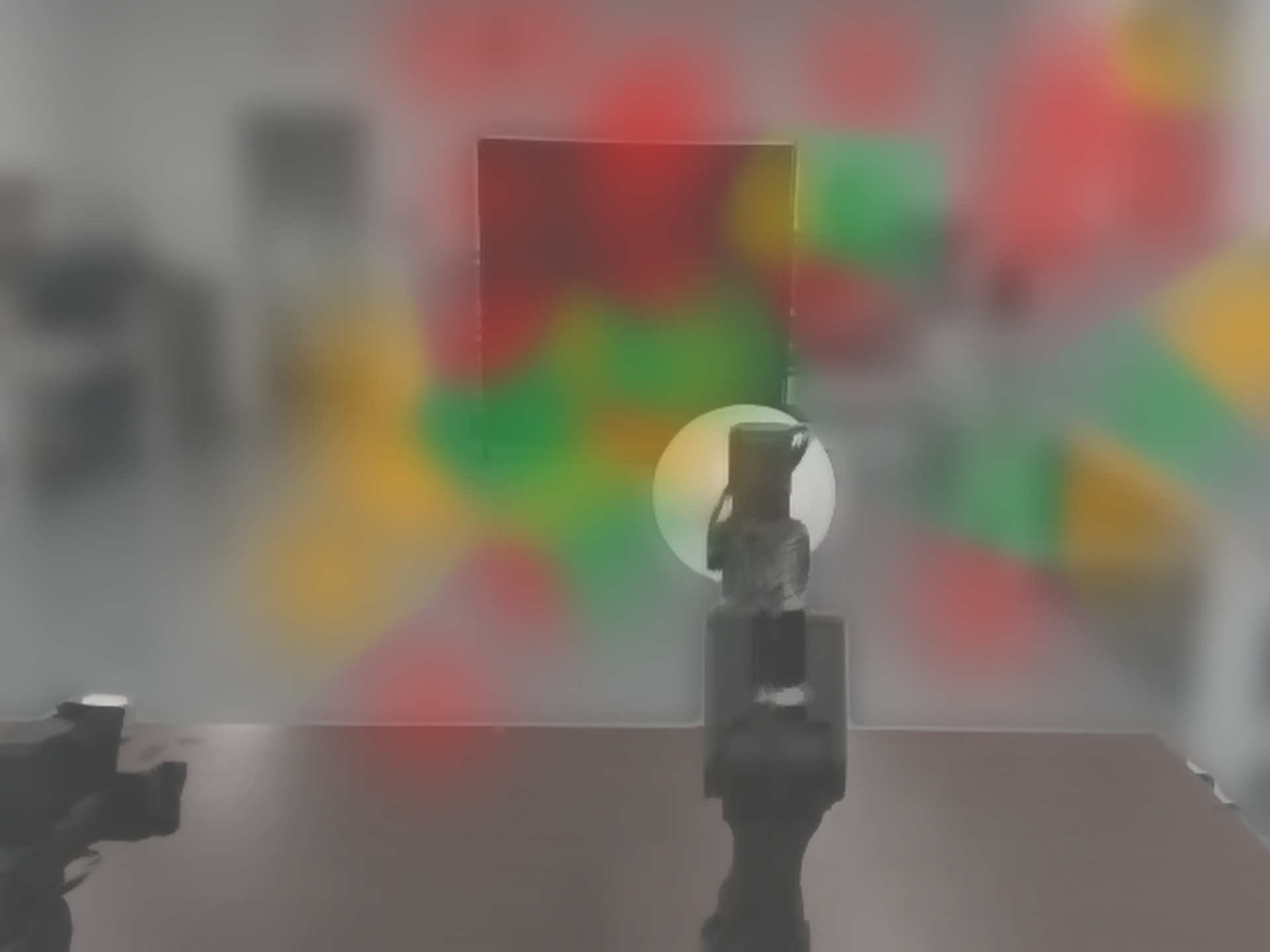} &
      \includegraphics[width=0.49\linewidth]{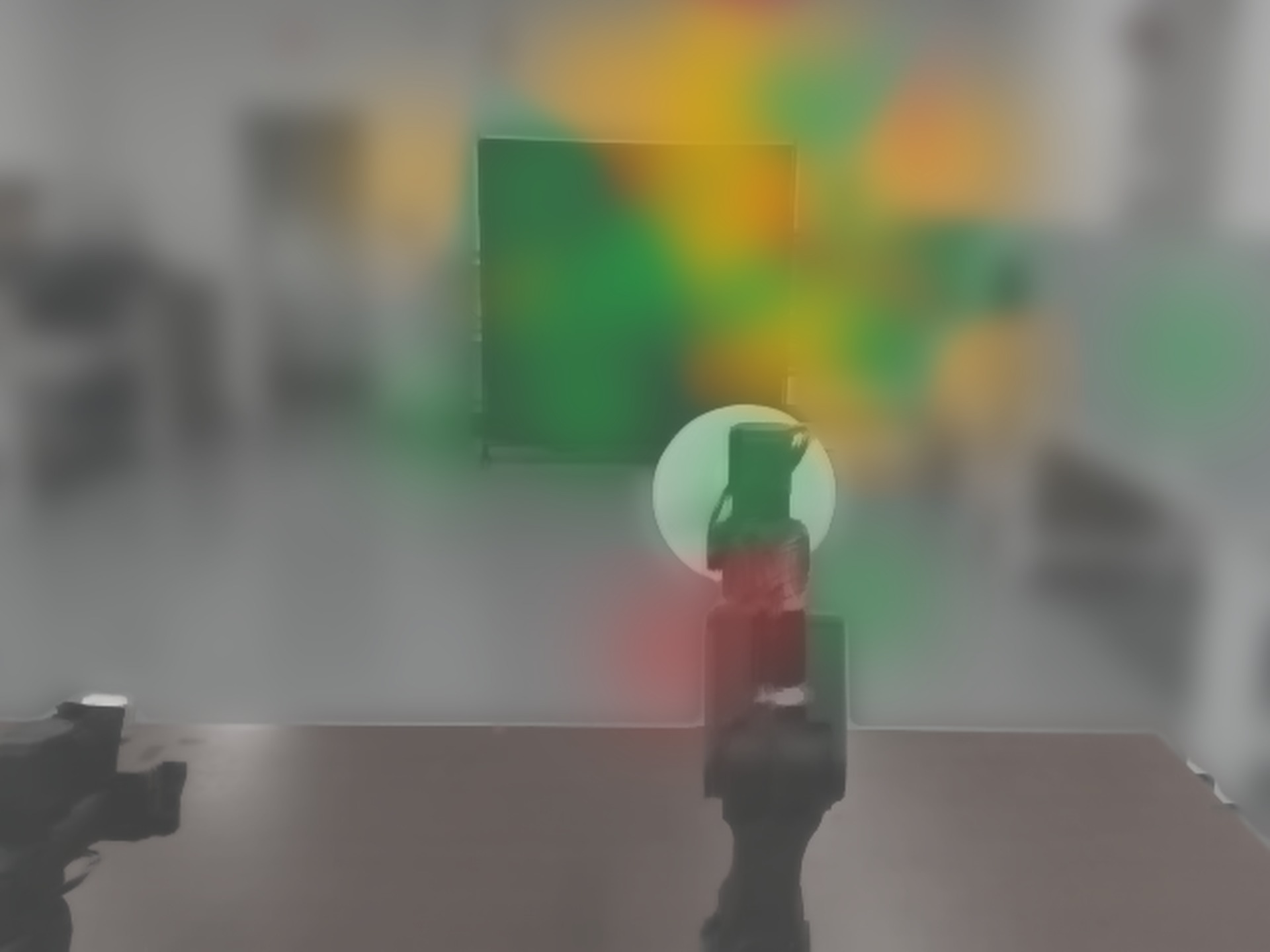} \\
      \footnotesize Human expert & \footnotesize \ours (ours)
    \end{tabular}
  \end{minipage}\hfill
  \begin{minipage}[c]{0.46\linewidth}
    \caption{\textbf{Catch statistcs.} Where each real-world throw ends up, seen from the head camera: success (green), half-success (yellow), and failed (red). We show that \ours can catch some of the balls that even the human expert teleoperating the robot is unable to catch. Please see the \websec{stats}{\emph{ExoDyn Catches a Much More Diverse Set of Balls}} section of our project webpage for every throw, played one after another.}
    \label{fig:catch_heatmap}
  \end{minipage}
\end{figure}

\subsection{Experimental Setup}
\label{sec:exp_setup}

\textbf{Hardware and perception.}
All experiments run on YAM Ultra arms \cite{i2rt_yam_ultra} with six joints each.
Every method uses the same hardware: one arm with a velcro-covered catcher plate for Ball Catch, one arm holding a lightsaber for Saber Defense, and two arms with parallel grippers for Bottle Handover.
Each method sees the scene through the robot's head camera, an Intel RealSense D435, which gives color and depth at $640 \times 480$ pixels and $30Hz$.
On Bottle Handover, the imitation baselines also use two wrist cameras.
A YOLO11 detector~\cite{jocher2024yolo11}, fine-tuned for the ball and the lightsaber and used off the shelf for the bottle, finds the object in each image.
The camera's depth then help project the ball, lightsaber, and the bottle in 3D space.

\noindent\textbf{Tasks.}
In Ball Catch, a person throws a velcro ball from about $6m$ away, and it reaches the robot about $0.6s$ after release, at about $8m/s$.
A throw counts as a full success when the ball sticks to the plate, a half success when it hits the plate and bounces off, and a failure when it misses the plate.
The total success rate counts a half success as 0.5.
In Saber Defense, a masked person who cannot see the robot swings or jabs a lightsaber at it from different directions.
An attack counts as a success when the robot's blade blocks or deflects it.
In Bottle Handover, a blindfolded person walks past the robot carrying a bottle, and the robot succeeds when it takes the bottle from the walking person's hand.

\noindent\textbf{Evaluation.}
In Ball Catch, we evaluate \ours on 100 throws and each baseline on 50. In Saber Defense, every method are evaluated with about 3 minutes of human lightsaber attacks. In Bottle Handover, every method are tested on 50 trials of human walking by.
The same person throws, attacks, or walks for every method.
Please see the \websec{rollouts}{\emph{Real-World Results}} section of our project webpage for videos of each method's rollouts on every task next to \ours's.

\noindent\textbf{Baselines.}
We compare against two families of baselines and against a human expert teleoperating the robot.
The imitation baselines are vision-language-action models fine-tuned on demonstrations teleoperated by a human expert.
$\pi_{0.5}$~\cite{intelligence2025pi05} predicts the next joint targets from the current camera images and joint positions.
$\pi_{0.5}$ + object state additionally receives the object's position history in the last few camera frames, fed and finetuned through injecting it as extra vlm context.
TEMPO~\cite{feng2026tempo} implicitly adds temporal contexts to the frames, built upon $\pi_{0.5}$.
All three train on the same demonstrations, recorded by a human expert teleoperating the arms with a gello leader arm~\cite{wu2023gello}: 50 episodes for Ball Catch and Bottle Handover, and 5 minutes (around $1000$ swings) for Saber Defense.
The sim-to-real baselines are trained with the same RL recipe as \ours with same rewards and input space, but the environment modeling follows each of their paper's recipe.
For Dynamics Randomization~\cite{peng2018sim}, we build the object motion from the task description alone: throws, swings, and walks are drawn from hand-set ranges, the ball flies along a parabola consistent with physics, and swings and walks follow straight lines.
Phys2Real~\cite{wang2026phys2real} adds one physical parameter to this simulator, the ball's air drag or the mass/inertia of the lightsaber or the bottle, randomizes it during training, and gives it to the policy as an input.
At deployment, it estimates the parameter by combining a VLM's guess with an estimate from the policy's recent observations.
Finally, the human expert who recorded the demonstrations performs the task live through the gello leader arm: 100 throws in Ball Catch and 5 minutes of attacks in Saber Defense.

\ours needs no teleoperation.
For each task, we record the object motion for about five minutes while the robot is powered off: 200 throws, five minutes of swings, and 20 walks past the robot.
Please see the \websec{recordings}{\emph{Exogenous Motion Modeling}} section of our project webpage for these recordings next to the same motion in simulation.
\ours's policy runs at $100Hz$ on an NVIDIA RTX 5090.
We train it in MuJoCo~\cite{todorov2012mujoco} with mjlab~\cite{zakka2026mjlab} on one NVIDIA RTX PRO 6000 Blackwell GPU for about 4 hours.

\subsection{Results and Analysis}
\label{sec:exp_main}
\textbf{Experimental Results.}
\Cref{tab:main_results} reports the success rate of every method.
\ours outperforms every baseline on all three tasks: it catches 64.5\% of throws, blocks 80.1\% of attacks, and completes 94.0\% of handovers, against at most 29.0\%, 24.3\%, and 74.0\% for the best baseline on each task.
It also succeeds more often than the human expert on Ball Catch (37.5\%) and Saber Defense (50.0\%).
Only on Bottle Handover, the slowest of the three tasks, does the human expert do better, completing every handover.

\begin{figure*}[t]
  \begin{minipage}[t]{0.47\linewidth}
    \centering
    \includegraphics[width=\linewidth]{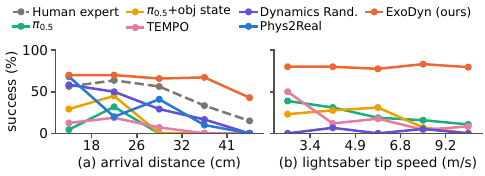}
    \caption{\textbf{Success against reach and speed.} Success rate against how far the ball arrives from robot arm in Ball Catch (a) and against the lightsaber's tip speed in Saber Defense (b). On far throws and fast attacks, \ours achieves consistent successes.}
    \label{fig:speed_success}
  \end{minipage}\hfill
  \begin{minipage}[t]{0.5\linewidth}
    \centering
    \includegraphics[width=\linewidth]{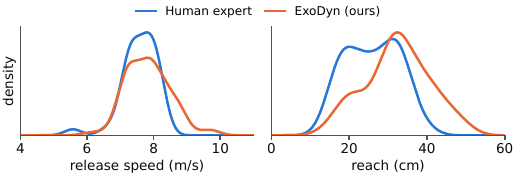}
    \caption{\textbf{Speed and reach of caught throws.} Release speed (left) and reach (right) of the throws caught in the real world, for the human expert teleoperating the robot (blue) and \ours (orange). \ours caught a much more diverse range of balls compared to the human expert.}
    \label{fig:speed_reach_dist}
  \end{minipage}
\end{figure*}

\begin{figure*}[t]
  \centering
  \includegraphics[width=\linewidth]{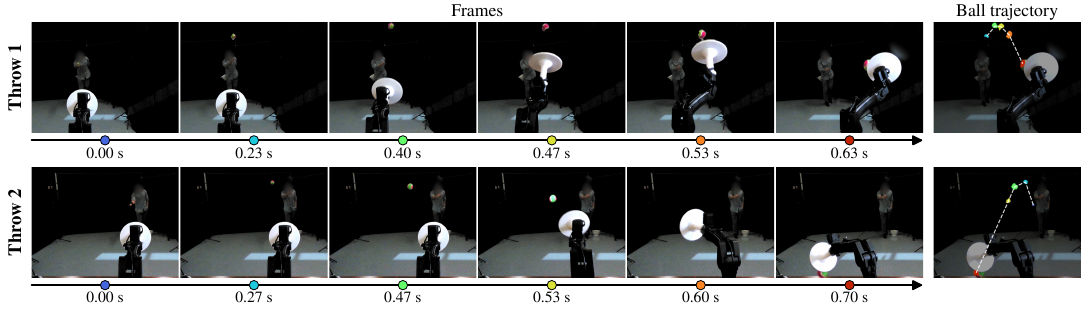}
  \caption{\textbf{Keyframe from Ball Catch.} \ours tilts the plate toward each throw and corrects its position as the ball comes in. Please see the \websec{rollouts}{\emph{Real-World Results}} section of our project webpage for more rollouts.}
  \label{fig:ball_reach}
\end{figure*}

\begin{figure*}[t]
  \centering
  \includegraphics[width=\linewidth]{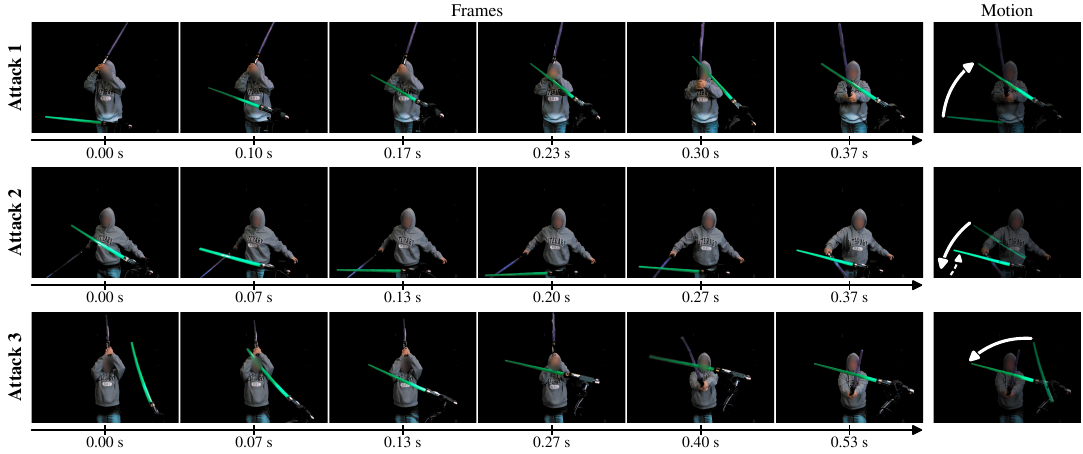}
  \caption{\textbf{Keyframe from Saber Defense.} \ours holds a horizontal guard and defend each strike with minimal movement. Please see the \websec{rollouts}{\emph{Real-World Results}} section of our project webpage for more rollouts.}
  \label{fig:saber_swing}
\end{figure*}

\noindent\textbf{Behavior Analysis.}
Additionally, we look beyond the success rates in \cref{tab:main_results} to understand what contributes to ExoDyn’s performance. We find out, \ours substantially outperforms all evaluated baselines for these three factors:  \textbf{broader success coverage}, \textbf{robustness to faster opponents}, and \textbf{emergent behaviors}.

\ours succeeds even when the object arrives far from the robot. In Ball Catch, \ours catches throws across the entire area the robot arm can reach, and its misses gather in one small region, as evident in \cref{fig:catch_heatmap}. The baselines mostly catch throws that arrive close to robot arm, and miss most of the rest, as shown in \cref{fig:catch_heatmap_all} in the appendix. As the required reach increases, \ours maintains a consistent success rate, and even for ball more than $41cm$ away from the arm, where all baselines fails to catch, \ours remains the only method with consistent catches, as seen in \cref{fig:speed_success}(a). In Saber Defense, \ours maintains a consistently high defense rate regardless of the opponent’s tip speed, as shown in \cref{fig:speed_success}(b). In contrast, baselines either perform poorly across all speeds or decline as the opponent’s tip speed increases, showing they struggle precisely when the task demands the fastest reactions.

These gains are achieved by emergent behaviors that were never taught. In Ball Catch, the rollouts show robot adjust its paddle orientation for fast throws and make mid-flight corrections as new detections arrive, as shown in \cref{fig:ball_reach}. In Throw 1, the paddle tilts from facing upward to facing forward in the final 0.1s before contact. In Throw 2, the paddle initially faces forward, but as the ball drops lower than expected, the arm repositions downward within 0.17s to meet it. In Saber Defense, \ours maintains a horizontal guard before the opponent initiates an attack, positioning the saber to intercept overhead strikes with minimal additional movement and lateral strikes through small adjustments, as shown in \cref{fig:saber_swing}. This posture is not scripted; it emerges from training. In the rollouts, rather than reacting with large movements, the robot traces the most efficient path to each interception and deflects the opponent’s saber with a small push, without counterattacking. To quantify this behavior, we track both sabers in the same video clips and measure their image-plane motion. Across $17$ rollouts and $263.2\,\mathrm{s}$ of video, the robot's saber center moves at an average rate of $300.5\,\mathrm{px/s}$, compared with the opponent's $331.0\,\mathrm{px/s}$. The difference is more pronounced in orientation: the robot's cumulative angular change averages $55.9^\circ/\mathrm{s}$, compared with the opponent's $91.8^\circ/\mathrm{s}$. The robot moves less than its opponent yet blocks $80.1\%$ of attacks, consistent with a strategy that combines a ready guard with limited corrective movements.

\subsection{Limits of Imitation}
\label{sec:exp_imitation}

Every imitation baseline learns from the behavior of a human expert teleoperating the robot, so it also learns the expert's timing.
Teleoperated by the human expert, the robot starts to move $0.553s$ on average after the opponent starts an attack, while an attack reaches the robot in a fraction of a second after it starts.
This delay includes both the person's reaction and the lag of the teleoperation system.
In Ball Catch, the human expert starts to move on average $0.2s$ after release, and the ball reaches the robot about $0.6s$ after release.
Please see the \websec{rollouts}{\emph{Real-World Results}} section of our project webpage for the human expert's rollouts, and the \websec{teleop}{\emph{Too Fast to Demonstrate: Try It Yourself}} section to try catching these throws yourself.

Teleoperation delay aside, the human expert also faces challenges in some more difficult parts of the tasks.
For example, in ball catch, the human expert succeeds on only 37.5\% of throws, as reported in \cref{tab:main_results}, they also miss most of the high throws: the plate catches the ball on only 3 of the 21 throws that are thrown more than $0.7m$ above the tabletop, while \ours catches 33 out of 38 throws in the same region, evident in \cref{fig:catch_heatmap}.
The throws the human expert catches are also the easier catches: slower and closer to the robot, as seen in \cref{fig:speed_reach_dist}.
\ours learns without demonstrations and is not bound by this limit: it succeeds on 64.5\% of throws against the human expert's 37.5\%, and on 80.1\% of attacks against 50.0\%.
The imitation baselines stay below even the success rate of the human expert who recorded their demonstrations, at 16.0\% of throws or fewer, as reported in \cref{tab:main_results}.

Better demonstrations alone do not close the gap.
We train $\pi_{0.5}$ on 45 of \ours's successful catches, about as many as the human expert's demonstrations, and these include harder throws that the human expert misses.
It catches 12.0\% of throws, about the same as when trained on the human expert's demonstrations (11.0\%) and far below \ours's 64.5\%.
Imitation is therefore limited both by its demonstrations and by its learning recipe, and \ours avoids both by learning in simulation without demonstrations.

\subsection{Sim-to-Real Transfer}
\label{sec:exp_sim2real}

We next ask whether success in simulation carries over to the real world.
\Cref{tab:sim_success} lists, for each policy trained in simulation, its success rate in its own simulator next to its real-world rate.
Both baselines lose most of their simulated success on every task, up to 98 percentage points on Saber Defense.
\ours loses only 12 percentage points on Ball Catch and does better in the real world than in simulation on the other two tasks.
By \cref{eq:success}, the two rates can differ through the scene gap, in the object's motion, and the actor gap, in the robot, its sensing, and the contact. On Saber Defense and Bottle Handover, the scene gap works in \ours's favor: the motion model generates a wider range of swings and walks than the person performs in our real-world evaluation, which makes the simulator the harder test.
The teaser video at the top of our \websec{teaser}{project webpage} shows how much more varied the generated motion is than the recorded motion.
\begin{table}[t]
  \caption{\textbf{Simulation vs.\ real world.} Success rate of each policy in the real world ($\leftarrow$ in its own simulator), with the best real-world rate in bold. Dynamics Randomization~\cite{peng2018sim} and Phys2Real~\cite{wang2026phys2real} lose most of their simulated success on the robot, while \ours transfer its success from sim to real.}
  \label{tab:sim_success}
  \centering
  \footnotesize
  \setlength{\tabcolsep}{4pt}
  \begin{tabular}{@{}l ccc@{}}
    \toprule
    Method & Ball Catch & Saber Defense & Bottle Handover \\
    \midrule
    Dynamics Rand.~\cite{peng2018sim} & 29.0 ($\leftarrow$ 66.7) & 1.9 ($\leftarrow$ 99.8) & 4.0 ($\leftarrow$ 23.3) \\
    Phys2Real~\cite{wang2026phys2real} & 27.0 ($\leftarrow$ 97.8) & 7.6 ($\leftarrow$ 99.5) & 0.0 ($\leftarrow$ 24.1) \\
    \midrule
    \ours (ours) & \textbf{64.5} ($\leftarrow$ 76.4) & \textbf{80.1} ($\leftarrow$ 56.5) & \textbf{94.0} ($\leftarrow$ 78.8) \\
    \bottomrule
  \end{tabular}
\end{table}

Two observations are consistent with the baselines' loss lying in the scene gap.
First, identifying physical parameters does not shrink the loss.
Phys2Real~\cite{wang2026phys2real} adds an identified physical parameter to the simulator of Dynamics Randomization~\cite{peng2018sim}, the ball's air drag or the mass of the lightsaber or the bottle, yet it still loses most of its simulated success on every task, and on Ball Catch it loses more than Dynamics Randomization, 71 percentage points against 38.
What remains is how the person moves the object, which no physical parameter describes.
Second, the baselines fail most where the object's motion depends most on the person.
Once released, a ball follows gravity and drag, so hand-set throws can resemble real ones, and both baselines keep at least a quarter of their simulated success on Ball Catch.
A lightsaber or a bottle is moved by the person for the entire episode, and no physical law predicts that motion; there, both baselines' real-world success rate drop to almost zero, and was behaving erratically due to unseen object motion. Please see the \websec{rollouts}{\emph{Real-World Results}} section of our project webpage for the baselines' rollouts.

\ours learns the object's motion from recordings, so its scene gap is the difference between generated and real motion.
We hold out around 20\% of the data from training the motion model.
The generated throws and swings match these held-out recordings about as closely as the training recordings do, and the \websec{recordings}{\emph{Exogenous Motion Modeling}} and \websec{generation}{\emph{Generating Scene Dynamics}} sections of our project webpage show recorded and generated motion.
Generated motion can also stand in for real motion in training: in simulation, a policy trained only on generated swings blocks the held-out real swings as often as one trained on the real swings themselves, 63.7\% against 63.9\%.
The Saber Defense policy we deploy never trains on a recorded swing and blocks 80.1\% of real attacks.

The actor gap, in the robot, its sensing, and the contact, is the usual sim-to-real gap, and we try to narrow it as prior work does, with a physics engine and randomization of the sensing, the robot, and the contact, as detailed in \cref{sec:method_actor}.
Please see the \websec{contact}{\emph{Soft Replay: Physics-Grounded Motion}} section of our project webpage for how a blocked swing stops at the robot's blade in simulation.

\section{Conclusion}
\label{sec:conclusion}
We presented \ours, a method for hyper-dynamic robot manipulation that decouples learning the scene dynamics from learning the actor dynamics.
Without demonstrations teleoperated by a human expert, it outperforms imitation and sim-to-real baselines on all three tasks.
We further show that imitation is limited by both the teacher and the learner: a human expert teleoperating the robot fails on the harder episodes, and even demonstrations that include them barely improve the learned policy's success.
Sim-to-real baselines, in turn, lose most of their simulated success in the real world, consistent with the large scene gap left by their hand-set object motion.
We hope this decoupling opens a path to other hyper-dynamic skills, where the scene's motion is learned by watching and the robot's behavior is learned by practice.

\section*{Acknowledgments}
We thank Georgia Gkioxari, Basavasagar Patil, and Sicheng He for throwing balls at our robot and interesting ideas at us!

\def\doi#1.{}
\bibliographystyle{plainnat}
\bibliography{main}

\clearpage
\appendix
\noindent{\LARGE\bfseries Appendix\par}
\vspace{0.5em}

\makeatletter\setlength{\@fptop}{0pt}\setlength{\@dblfptop}{0pt}\setlength{\@fpsep}{10pt}\setlength{\@dblfpsep}{10pt}\makeatother
\renewcommand{\topfraction}{0.95}\renewcommand{\dbltopfraction}{0.95}\renewcommand{\textfraction}{0.05}
\renewcommand{\floatpagefraction}{0.6}\renewcommand{\dblfloatpagefraction}{0.6}
\setcounter{topnumber}{4}\setcounter{dbltopnumber}{3}\setcounter{totalnumber}{6}

\newcommand{\webref}[3]{\par\noindent$\blacktriangleright$~\textbf{Please see the \websec{#1}{\emph{#2}} section of the project webpage} #3\par}

\noindent\textbf{Please see our project webpage, \url{https://exodyn-robot.github.io/}, for a complete collection of videos rollouts and renders this appendix describes.}

\section*{Overview}
This appendix gives the proof behind the scene gap and the actor gap, the settings needed to reproduce \ours, the details of our evaluation and figures, and ablations of the actor on Ball Catch.
The webpage plays the real-world rollouts of every method on every task, the recorded and generated motion, soft replay in simulation, and an interactive catch game.
Each part of this appendix points to the section of the webpage that shows it, and \cref{fig:web_method,fig:web_eval,fig:web_stats} show snapshots of these sections.
\begin{itemize}
  \item \textbf{\Cref{sec:suppl_bound}, \emph{How far simulation can mispredict the real success rate}.} Supplements \cref{sec:method_split}. Proves that the difference between the real and simulated success rates is at most the scene gap plus the actor gap.
  \item \textbf{\Cref{sec:suppl_impl}, \emph{Implementation details}.} Supplements \cref{sec:method_env,sec:method_couple,sec:method_actor}. Lists the settings of the motion model in \cref{tab:impl} and of the actor's training in \cref{tab:supp_training}, and gives the guidance force, the rewards, the randomization, and the deployment.
  \item \textbf{\Cref{sec:supp_eval}, \emph{Perception, evaluation, and measurements}.} Supplements \cref{sec:exp_setup,sec:exp_main,sec:exp_sim2real}. Describes the object detectors, how each trial is scored, and how \cref{fig:catch_heatmap,fig:speed_success,fig:speed_reach_dist} are measured; \cref{sec:supp_fidelity} compares generated motion with held-out recordings in \cref{tab:supp_fidelity}.
  \item \textbf{\Cref{sec:suppl_catch_map}, \emph{Catch locations of every method}.} Supplements \cref{sec:exp_main}. Extends \cref{fig:catch_heatmap} to every method in \cref{fig:catch_heatmap_all}.
  \item \textbf{\Cref{sec:supp_baselines}, \emph{Baselines}.} Supplements \cref{sec:exp_setup}. Gives the inputs, training, and inference latency of $\pi_{0.5}$, $\pi_{0.5}$ + object state, and TEMPO, the hand-set motion ranges of Dynamics Randomization, and the physical parameter Phys2Real estimates.
  \item \textbf{\Cref{sec:supp_ball_ablations}, \emph{Ball Catch ablations}.} Ablates the actor's input and randomization on Ball Catch in \cref{tab:ablation_input,tab:ablation_dr}.
\end{itemize}

\section{How far simulation can mispredict the real success rate}
\label{sec:suppl_bound}

With the notation of \cref{sec:method_split}, the real and simulated success rates of a policy $\pi$ are $J(\pi) = \mathbb{E}_{\bar{x} \sim p_e}[g_\pi(\bar{x})]$ and $\hat{J}(\pi) = \mathbb{E}_{\bar{x} \sim \hat{p}_e}[\hat{g}_\pi(\bar{x})]$.
Then
\begin{equation}
\big|J(\pi) - \hat{J}(\pi)\big| \le \mathrm{TV}(p_e, \hat{p}_e) + \mathbb{E}_{\bar{x} \sim p_e}\big|g_\pi(\bar{x}) - \hat{g}_\pi(\bar{x})\big|,
\label{eq:bound}
\end{equation}
where $\mathrm{TV}(p, q) = \max_A |p(A) - q(A)|$ is the total variation distance, the largest difference in probability that the real and simulated motion distributions give to any set of motions.
The first term is the scene gap, the error in the object's motion; the second is the actor gap, the error in the robot, its sensing, and the contact, averaged over real motions.

\noindent\emph{Proof.}
Write $J - \hat{J} = \mathbb{E}_{p_e}[g_\pi - \hat{g}_\pi] + \big(\mathbb{E}_{p_e}[\hat{g}_\pi] - \mathbb{E}_{\hat{p}_e}[\hat{g}_\pi]\big)$.
The first term is at most the second term of \cref{eq:bound}.
Since $\hat{g}_\pi$ takes values in $[0, 1]$, the second is at most $\int_{p_e > \hat{p}_e} (p_e - \hat{p}_e)\, d\bar{x} = \mathrm{TV}(p_e, \hat{p}_e)$, and likewise with $p_e$ and $\hat{p}_e$ exchanged. \hfill$\square$

\section{Implementation details}
\label{sec:suppl_impl}

This section gives the settings of the motion model, listed in \cref{tab:impl}, the guidance force, and the actor's training, listed in \cref{tab:supp_training}.

\begin{figure*}[t]
  \centering
  \setlength{\tabcolsep}{0.5pt}
  \begin{tabular}{ccccccc}
    \includegraphics[width=0.14\linewidth]{fig/catch_teleop.jpg} &
    \includegraphics[width=0.14\linewidth]{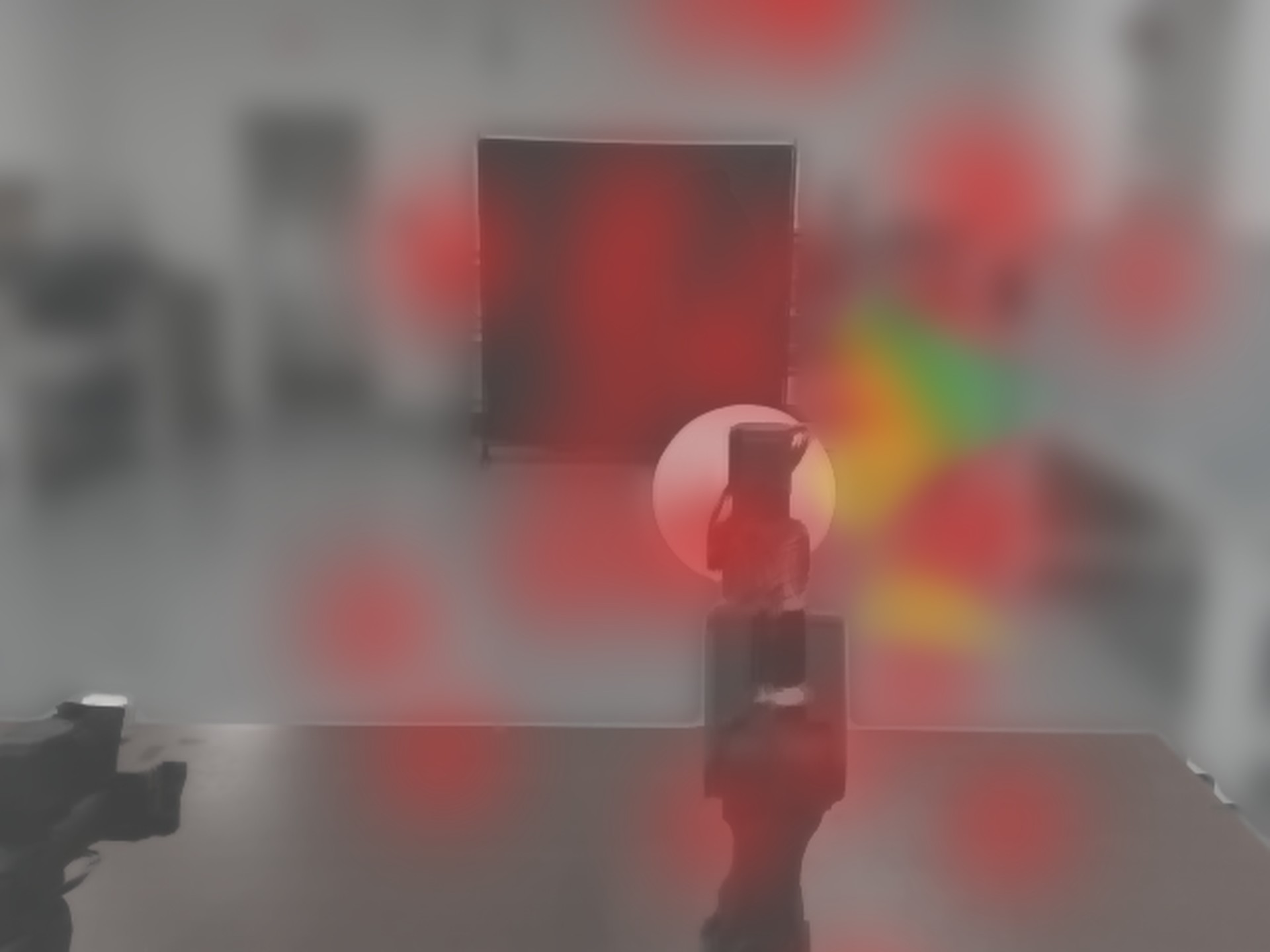} &
    \includegraphics[width=0.14\linewidth]{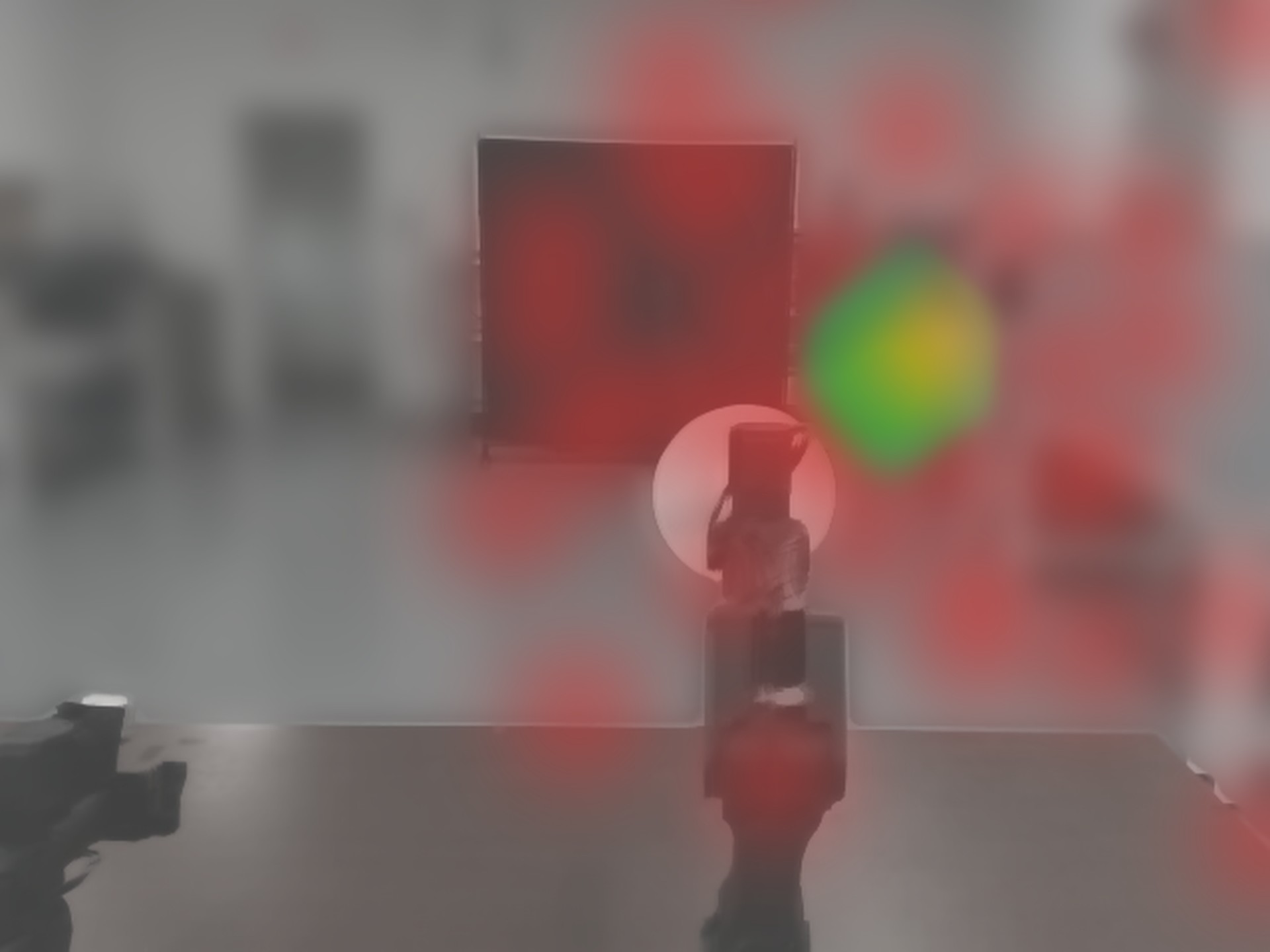} &
    \includegraphics[width=0.14\linewidth]{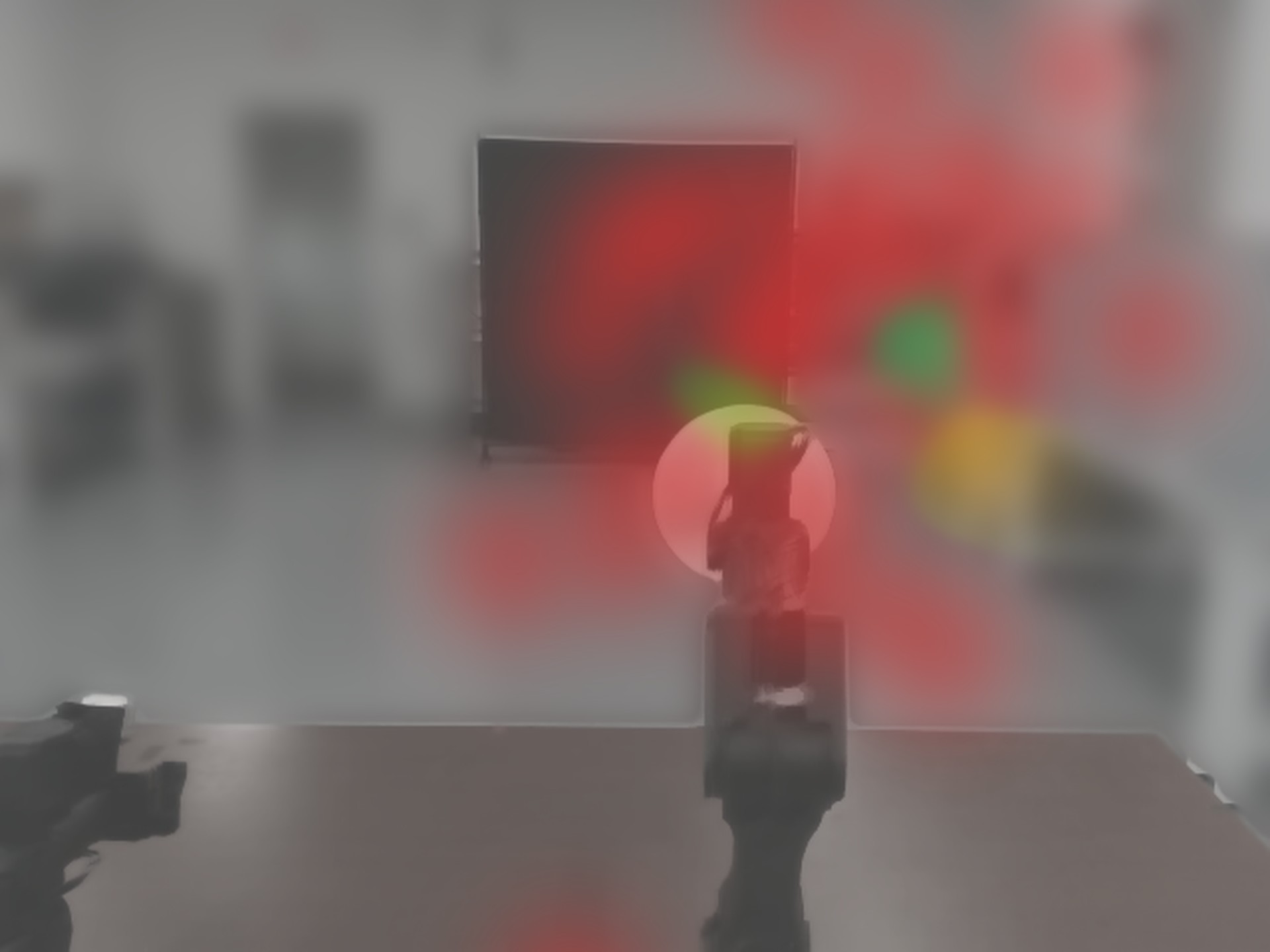} &
    \includegraphics[width=0.14\linewidth]{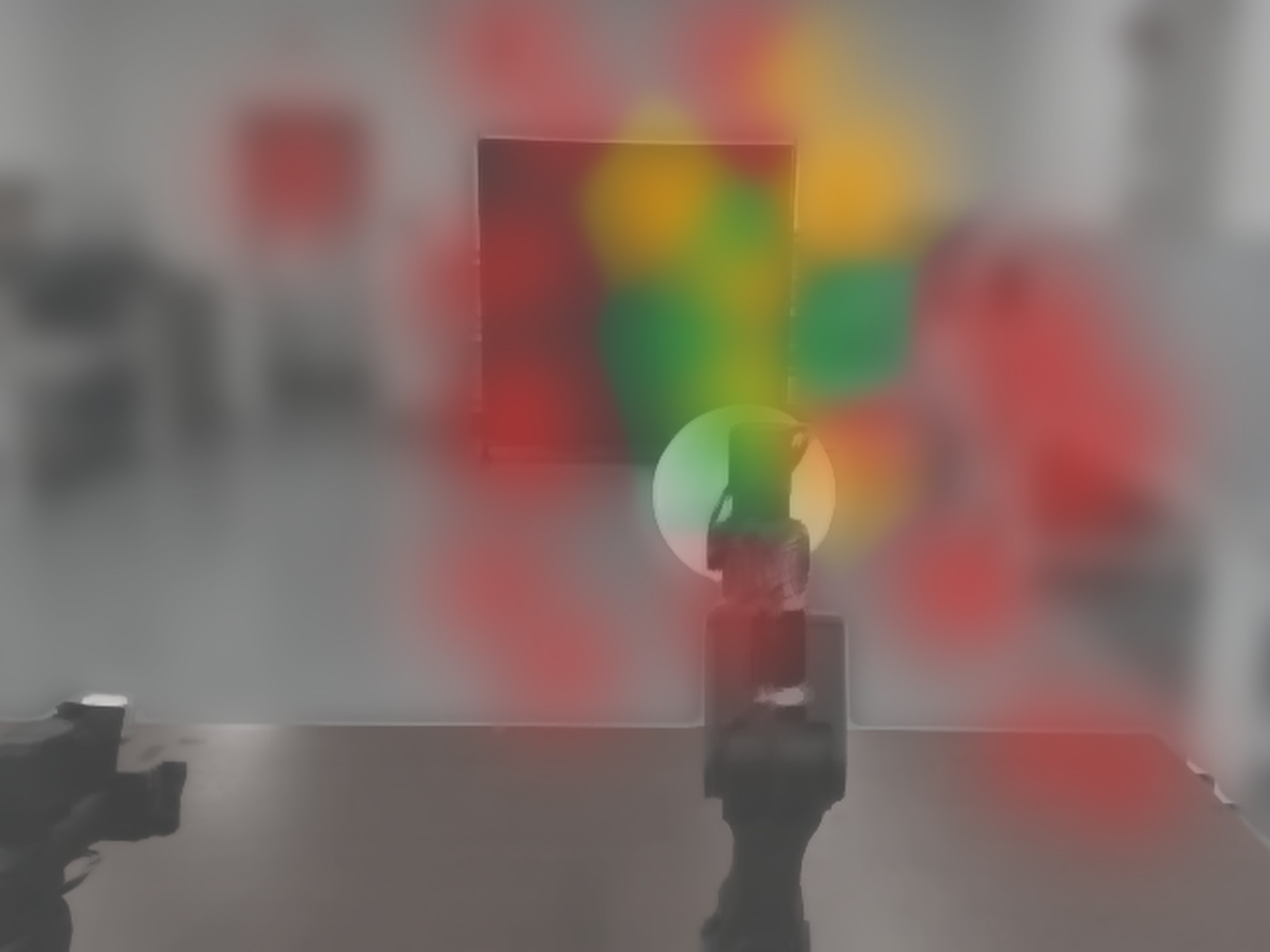} &
    \includegraphics[width=0.14\linewidth]{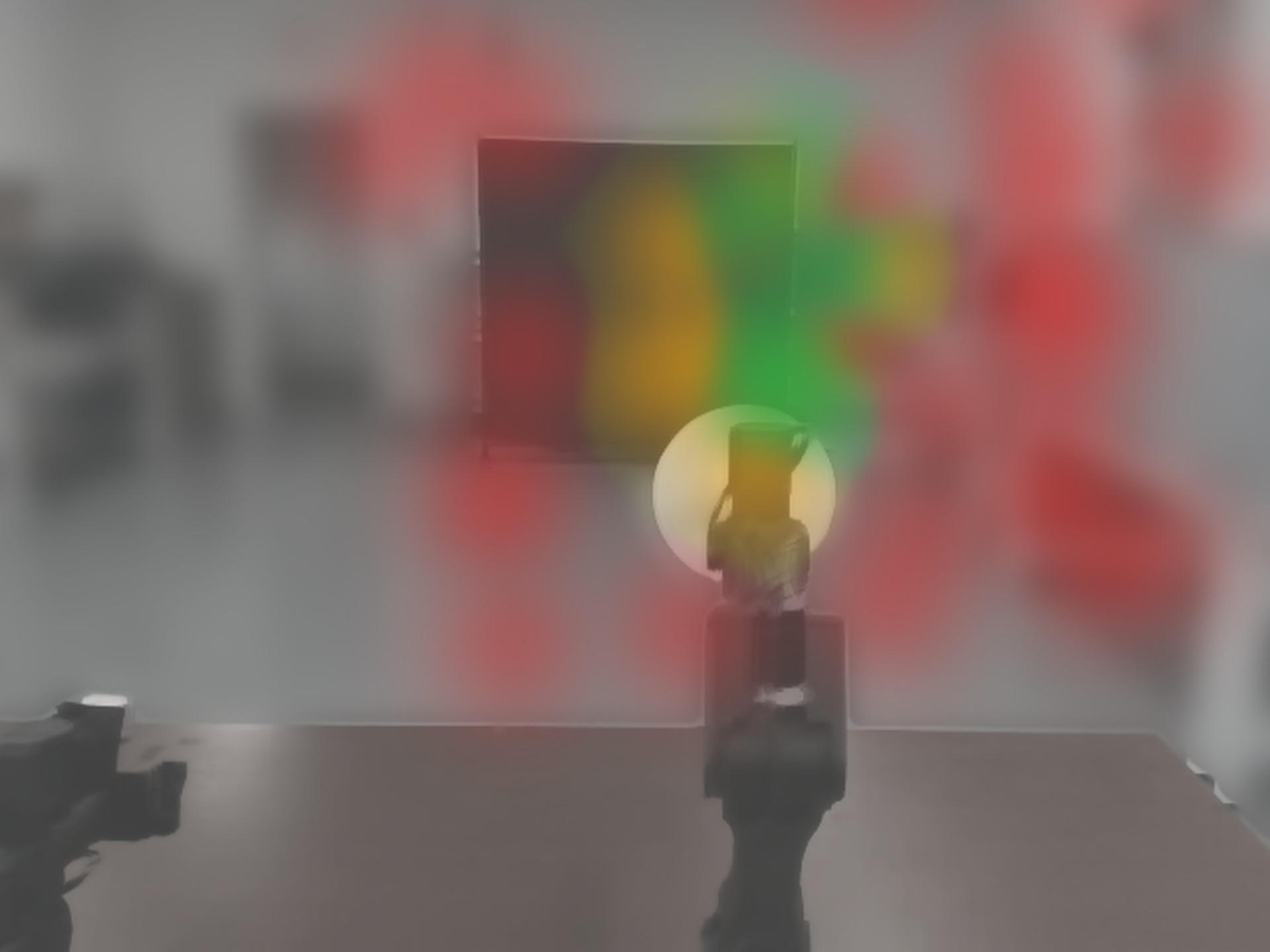} &
    \includegraphics[width=0.14\linewidth]{fig/catch_dream.jpg} \\
    \footnotesize Human expert & \footnotesize $\pi_{0.5}$ & \footnotesize $\pi_{0.5}$+obj state & \footnotesize TEMPO &
    \footnotesize Dynamics Rand. & \footnotesize Phys2Real & \footnotesize \ours (ours)
  \end{tabular}
  \caption{\textbf{Catch locations of every method.} Where each real-world throw ends up for every method, seen from the head camera: success (green), partial (yellow), and failed (red). The baselines mostly catch throws that arrive close to the plate's ready position. Please see the \websec{stats}{\emph{ExoDyn Catches a Much More Diverse Set of Balls}} section of the project webpage for the throws, played one after another.}
  \label{fig:catch_heatmap_all}
\end{figure*}

\noindent\textbf{Motion model.}
A segment of 45 steps at $30Hz$ covers a throw from its release to the robot, at most $1.0s$, with margin, so a throw is generated as one segment with no preceding segment.
Lightsaber swings are generated in $12s$ sequences, segment by segment, each conditioned on the last 15 steps of the previous one; the preceding segment is dropped in 15\% of training samples so that the same model also generates the first segment, and consecutive segments are blended over 10 steps.
A lightsaber's motion is the hand position, $12cm$ behind the blade's emitter, and the blade's direction, expressed in a frame centred on the person.
We augment the recordings only in where the motion happens, not in how the object moves: each training motion is rotated about the vertical axis, mirrored, and shifted by a few centimeters, which places the person at a new spot around the robot, while the shape of each motion, and the speed and timing of each throw, still come from the recordings.
Rotating a throw by up to $10^\circ$ moves its release by up to $1m$ sideways at $6m$.
Dynamics Randomization draws throws from about the same spread, up to $1m$ to the side, yet loses most of its simulated success in the real world, as reported in \cref{tab:sim_success}, so the spread alone does not explain the difference.
For the lightsaber, we also vary the tempo of each recorded swing by 0.8 to 1.25, which changes its speed but keeps its shape; a throw's timing is set by gravity, so throws are never rescaled in time.
The loss compares the generated segment and its frame-to-frame differences with the real one, on normalized data, with weight 10 on the differences.
\webref{generation}{Generating Scene Dynamics}{for videos of the model denoising a throw, a swing, and a walk; \cref{fig:web_method}(a) shows a snapshot.}

\begin{table}[!tbp]
  \caption{\textbf{Motion diffusion model.} Settings left out of \cref{sec:method_env}.}
  \label{tab:impl}
  \centering
  \footnotesize
  \setlength{\tabcolsep}{3pt}
  \newcommand{\val}[1]{\parbox[t]{0.54\linewidth}{\raggedright #1\strut}}
  \begin{tabular}{@{}ll@{}}
    \toprule
    Recordings & \val{200 throws (ball); one 322-s clip, 209 strokes (lightsaber)} \\
    Held out & \val{every 5th throw; every 5th 12-s block} \\
    Motion & \val{3D position (ball); hand position and blade direction (lightsaber)} \\
    Sampling rate & $30Hz$ \\
    Segment length & \val{15 preceding, 45 generated steps (0.5, $1.5s$)} \\
    Denoiser & \val{transformer, 6 layers, width 256, 4 heads, predicts the clean segment} \\
    Noise schedule & cosine, 100 steps \\
    Velocity loss weight & 10 \\
    Preceding segment dropped & \val{in 15\% of training samples (lightsaber)} \\
    Sampler & DDIM~\cite{song2021ddim}, 100 steps \\
    Training & \val{AdamW, learning rate $2 \times 10^{-4}$, batch 256, EMA 0.999; 40k steps (ball), 12k steps (lightsaber)} \\
    Augmentation & \val{ball: yaw $\pm 10^\circ$, mirror, offset $\pm 5cm$; lightsaber: yaw $\pm 20^\circ$, mirror, offset $\pm 5cm$, tempo 0.8 to 1.25} \\
    Generated library & \val{100{,}000 throws; 4{,}000 swing sequences of $12s$} \\
    \bottomrule
  \end{tabular}
\end{table}

\noindent\textbf{Guidance force.}
At every physics step, the guidance force $F_t$ in \cref{eq:newton} is
\begin{align}
v^{\mathrm{des}}_t &= \dot{\bar{x}}_t + \mathrm{clip}\big(K_p(\bar{x}_t - s_t),\, v_{\max}\big), \nonumber\\
F_t &= \mathrm{clip}\big(m(\ddot{\bar{x}}_t + K_v(v^{\mathrm{des}}_t - v_t)),\, F_{\max}\big) - m g,
\label{eq:guidance}
\end{align}
where $\bar{x}_t$ is the position of the intended motion, $s_t$ and $v_t$ are the object's simulated position and velocity, and $\mathrm{clip}(u, c)$ scales $u$ down to norm at most $c$.
The first line sets a desired velocity: the velocity of the intended motion, plus a pull back toward its position that grows with the position error by $K_p$ and is limited to $v_{\max}$, so a displaced object returns no faster than that.
The second line turns it into a force: the acceleration of the intended motion, plus a correction of the velocity error by $K_v$, limited to $F_{\max}$, or $F_c$ in contact; $-mg$ cancels the simulator's gravity, which the intended acceleration already contains.
$F_{\max}$ is large enough that a free object follows its intended motion closely: a generated throw already contains gravity and air drag, so we turn off the simulator's own air drag for the ball, and the simulated ball stays within $1mm$ of its intended flight until it touches something.
When the object touches the robot, the limit drops to $F_c$, sampled per episode, and for the lightsaber it returns to $F_{\max}$ once the blades part, so a parried swing resumes its intended motion.
Nothing pushes a ball after its release, so its guidance switches off at its first contact, and the person lets go of the bottle once the gripper squeezes it.
\webref{contact}{Soft Replay: Physics-Grounded Motion}{for a video of a simulated swing that the robot's blade stops, next to the swing's intended motion; \cref{fig:web_method}(b) shows a snapshot.}

\begin{figure*}[t]
  \centering
  \setlength{\tabcolsep}{6pt}
  \begin{tabular}{cc}
    \includegraphics[height=0.26\linewidth]{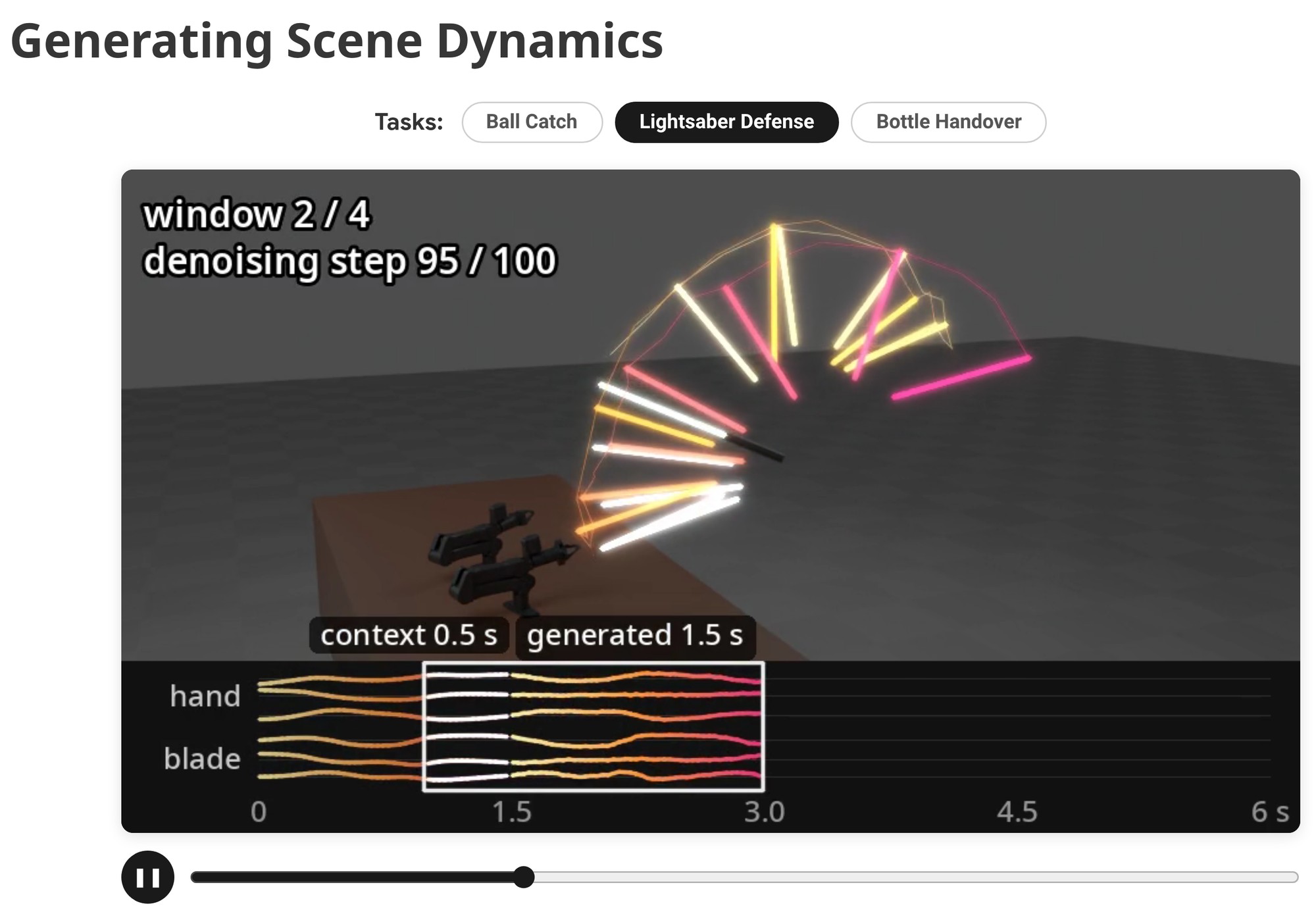} & \includegraphics[height=0.26\linewidth]{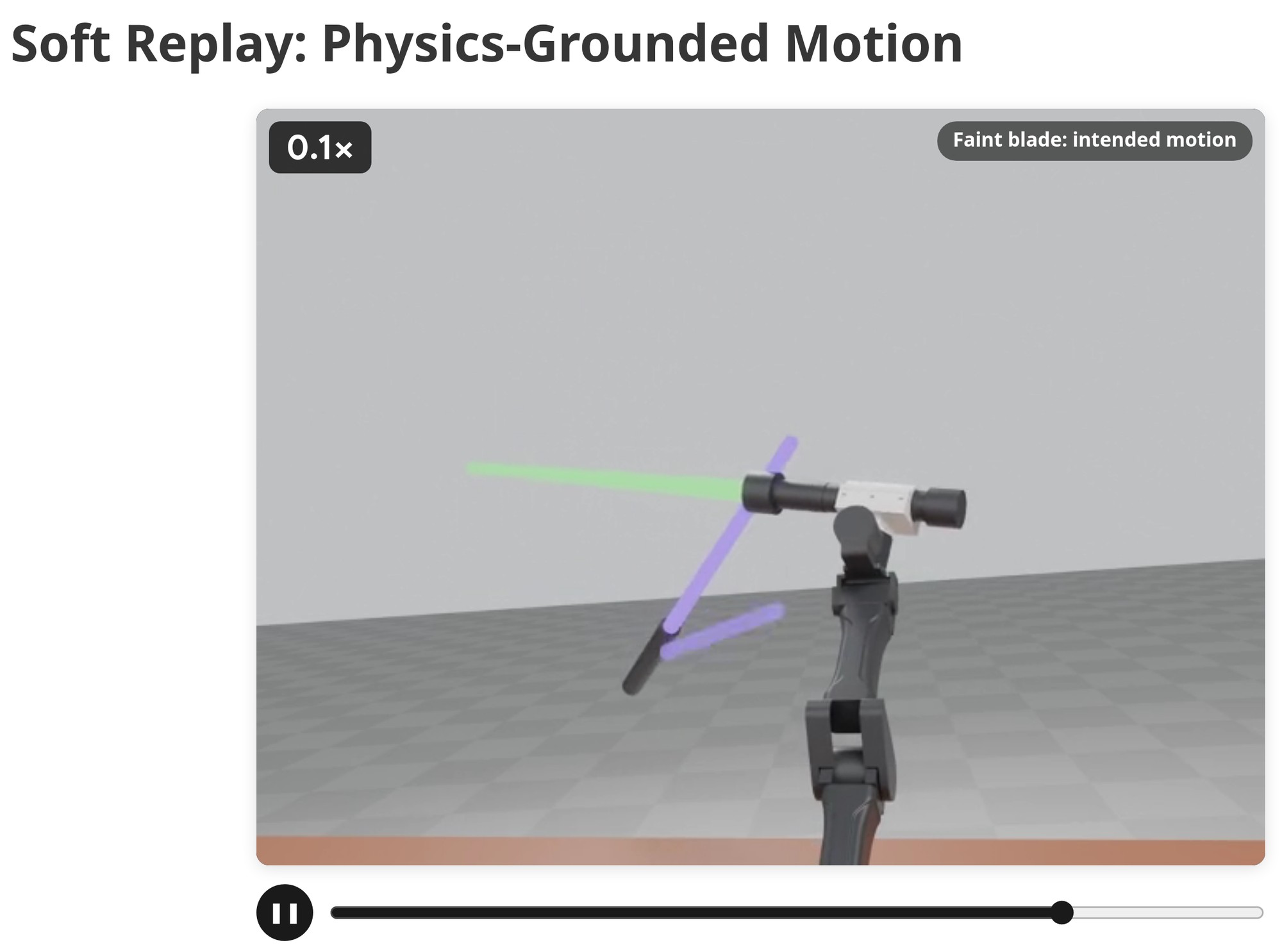} \\
    \small (a) Generating Scene Dynamics & \small (b) Soft Replay
  \end{tabular}
  \caption{\textbf{Project webpage: generating and replaying motion.} (a) The motion diffusion model denoises a lightsaber swing one $1.5s$ segment at a time, each conditioned on the last $0.5s$ of the one before. (b) In soft replay, the robot's blade stops the simulated lightsaber, while the faint blade shows the swing's intended motion. Please see the \websec{generation}{\emph{Generating Scene Dynamics}} and \websec{contact}{\emph{Soft Replay: Physics-Grounded Motion}} sections of the project webpage for the videos.}
  \label{fig:web_method}
\end{figure*}

\noindent\textbf{Actor training.}
\Cref{tab:supp_training} lists the actor's observations, actions, and PPO settings for each task.
Each reward pays for success and shapes the approach to it, with penalties that keep the arm's motion smooth and away from the table.
The main terms are:
\begin{itemize}
  \item Ball Catch: catch $+200$, and shaping toward the plate's closest approach to the ball and toward hitting the plate's centre.
  \item Saber Defense: hit $-200$, a guard term that grows as the robot's blade nears the opponent's, and $+20$ for blocking an attack.
  \item Bottle Handover: success $+200$, and shaping for reaching the bottle, squeezing it, and closing the gripper while the bottle is centred between the pads.
\end{itemize}
Randomized per episode:
\begin{itemize}
  \item Ball Catch: detection noise and bias, missed and late detections, detection latency, the camera's pose, command delay of 0 to $30ms$, and the plate's contact properties.
  \item Saber Defense: where the person stands ($0.45$ to $1.0m$ beyond the hit region, $\pm 0.4m$ sideways, $0.25$ to $0.55m$ high, facing $\pm 0.25$ rad) and the swing's pace (0.7 to 1.15); the person's push $F_c$; detection noise, missed frames, and latency; command delay of 0 to $20ms$.
  \item Bottle Handover: detection noise, camera calibration error, command delay of 0 to $20ms$, the bottle's mass, size, and friction, the grip force, the arm's torque limits and joint friction, and where the person walks.
\end{itemize}
Constraints and randomizations are added in stages, starting from an easier version of each task.

\noindent\textbf{Deployment.}
The trained actor runs at $100Hz$ and receives the latest detections, each with its age, from the detector running at the camera's $30Hz$.
For Ball Catch and Saber Defense, the joint position targets are tracked by a PD controller with gravity feed-forward, with gains 80, 80, 80, 40, 10, 10 and damping 5, 5, 5, 1.5, 1.5, 1.5 from the base joint to the wrist.

\begin{table*}[t]
  \caption{\textbf{Actor training per task.} All three actors are trained with PPO~\cite{schulman2017ppo} in MuJoCo~\cite{todorov2012mujoco} with mjlab~\cite{zakka2026mjlab}, with a $2ms$ physics step and the actor at $100Hz$; actor and critic are MLPs with hidden sizes 512, 256, 128, ELU activations, and observation normalization, and the critic also receives the true object state; PPO uses a learning rate of $10^{-3}$ with an adaptive schedule (target KL 0.01), clip 0.2, 5 epochs, 4 minibatches, and 24 steps per environment per iteration.}
  \label{tab:supp_training}
  \centering
  \footnotesize
  \setlength{\tabcolsep}{4pt}
  \begin{tabular}{@{}p{0.13\linewidth}p{0.27\linewidth}p{0.27\linewidth}p{0.27\linewidth}@{}}
    \toprule
    & Ball Catch & Saber Defense & Bottle Handover \\
    \midrule
    Episode & $3s$ & $8s$ & $6s$ \\
    Action & 6 joint position targets & 6 joint position targets & 2 arms, each 6 joint position targets and a gripper command \\
    Action filters & $10Hz$ low-pass, safety filter $3cm$ above the table & $5Hz$ low-pass with a speed cap, workspace guard, safety filter $3cm$ above the table & $10Hz$ low-pass, each arm kept $5cm$ off the midline \\
    Actor input & joint positions, velocities, commanded targets, 32 detections of $(x, y, z, \text{age}, \text{valid})$ & joint positions, velocities, commanded targets, 8 detections of (blade emitter $xyz$, tip $xyz$, age, valid) & joint positions and velocities of both arms and grippers, commanded targets, 8 detections of $(x, y, z, \text{age}, \text{valid})$ \\
    $\gamma$, $\lambda$, entropy & 0.995, 0.975, 0.005 & 0.99, 0.95, 0.002 & 0.99, 0.95, 0.003 \\
    Scale & 4096 environments, 9{,}597 iterations, $2h$ on one GPU & 4096 environments, 6{,}000 iterations, $4h$ on one GPU & 5{,}900 iterations \\
    \bottomrule
  \end{tabular}
\end{table*}

\section{Perception, evaluation, and measurements}
\label{sec:supp_eval}

\begin{figure*}[t]
  \centering
  \setlength{\tabcolsep}{6pt}
  \begin{tabular}{cc}
    \includegraphics[height=0.26\linewidth]{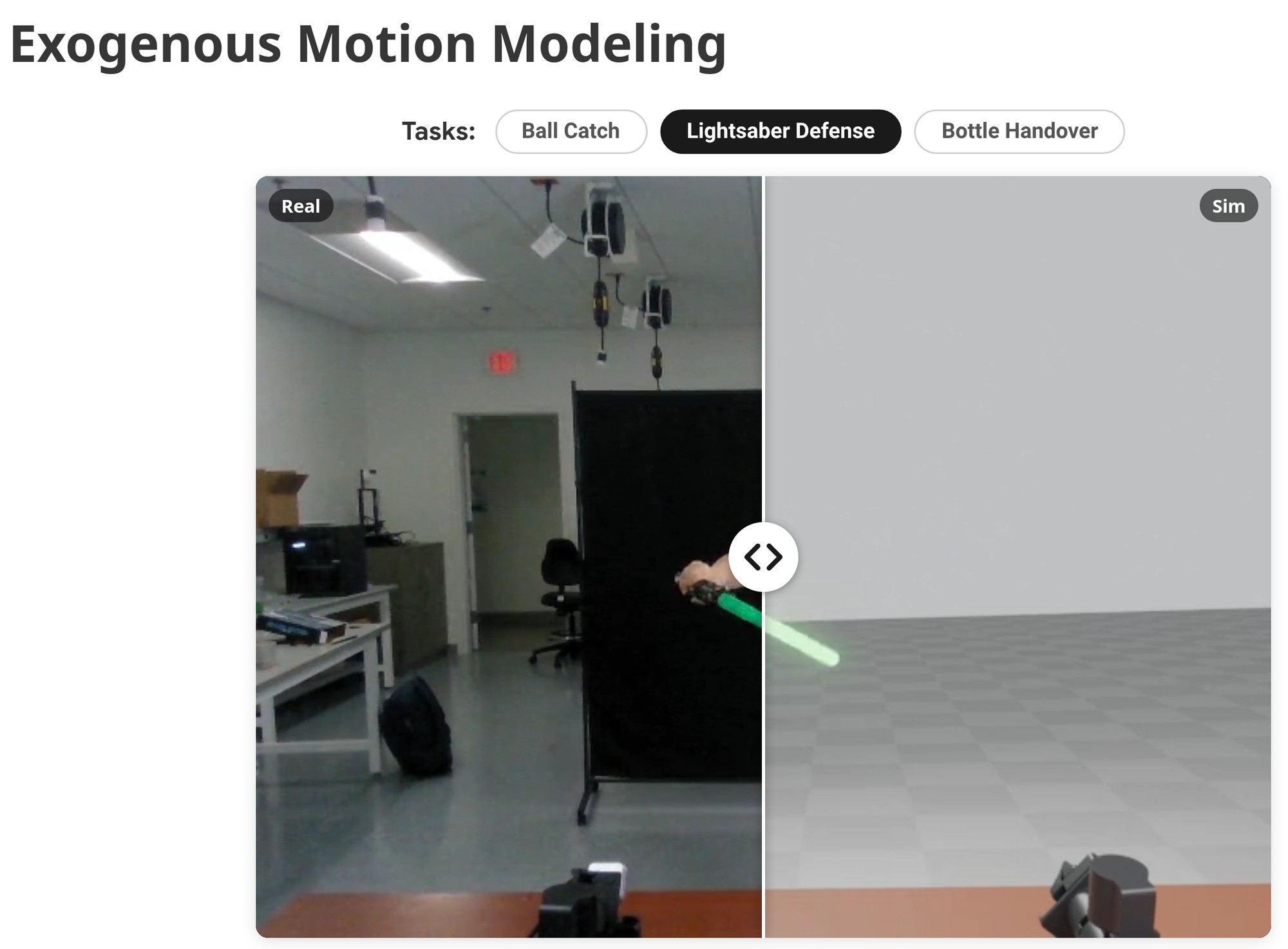} & \includegraphics[height=0.26\linewidth]{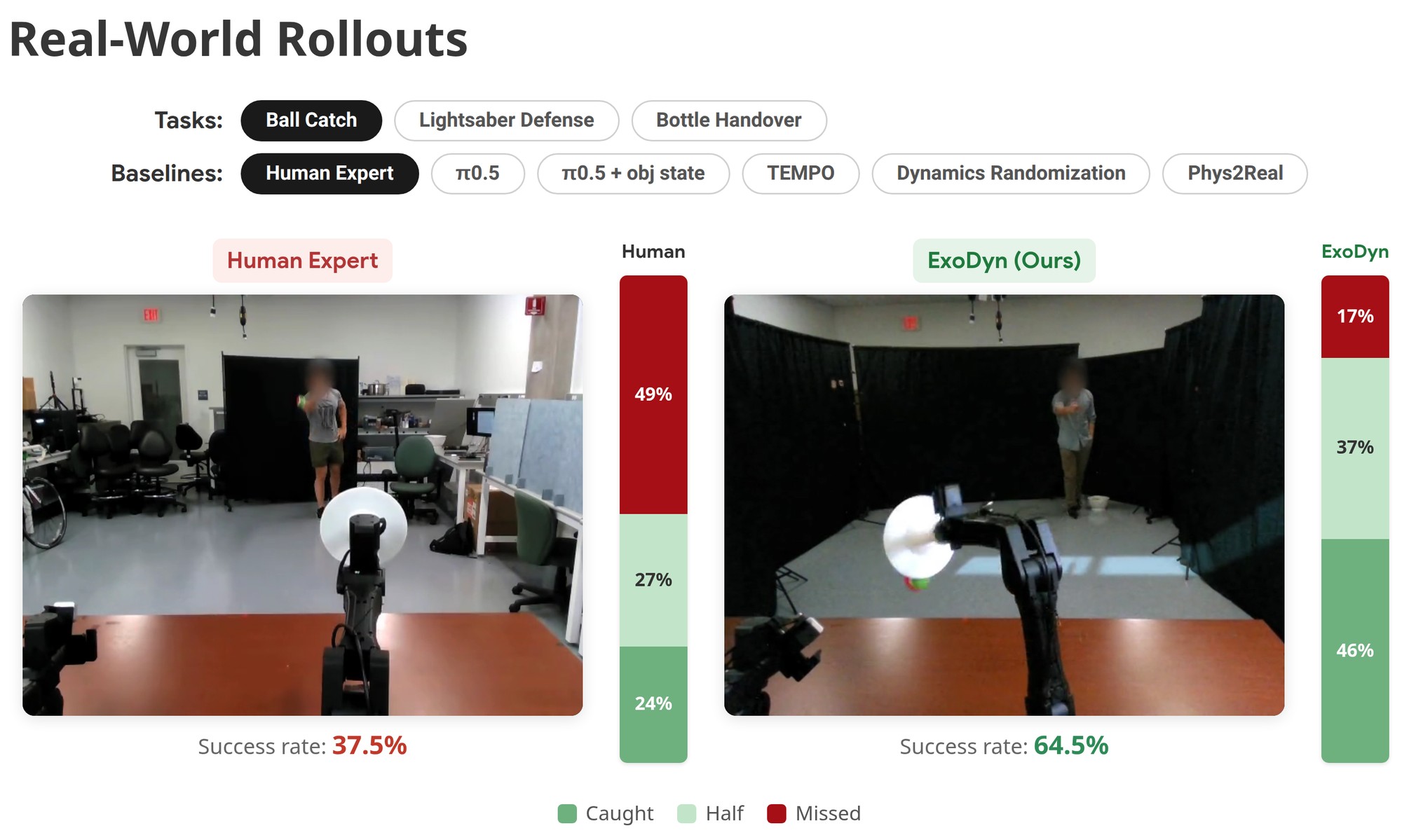} \\
    \small (a) Exogenous Motion Modeling & \small (b) Real-World Rollouts
  \end{tabular}
  \caption{\textbf{Project webpage: recordings and rollouts.} (a) A recorded lightsaber swing, left of the divider, continues as the same motion in the simulator, right of it. (b) The real-world rollouts of a baseline, here the human expert teleoperating the robot, play next to \ours's on the same task, with each method's success rate and its share of caught, half-caught, and missed throws. Please see the \websec{recordings}{\emph{Exogenous Motion Modeling}} and \websec{rollouts}{\emph{Real-World Results}} sections of the project webpage for the videos of every task and method.}
  \label{fig:web_eval}
\end{figure*}

\noindent\textbf{Perception.}
The ball detector is YOLO11s~\cite{jocher2024yolo11} fine-tuned on 1{,}965 head-camera images of our ball and 4{,}231 images of balls from other recordings, with 1{,}149 images for validation, at an input size of 960 pixels.
Each ball detection is placed in 3D with the camera's aligned depth.
The lightsaber detector is a YOLO11s pose model with three keypoints along the blade, fine-tuned on 1{,}030 labelled frames, and the blade is placed in 3D with depth.
The bottle is found by an off-the-shelf YOLO11x segmentation model and placed in 3D with the aligned depth.
\webref{recordings}{Exogenous Motion Modeling}{for each task's recording next to the same motion placed in the simulator; \cref{fig:web_eval}(a) shows a snapshot.}

\noindent\textbf{Evaluation protocol.}
In Ball Catch, each throw is scored as a full success when the ball sticks to the plate, a half success when it hits the plate and bounces off, and a failure otherwise; throws that the thrower aborts are not counted.
In Saber Defense, swings are found in the head-camera video from the blade tip's 2D track, a tip faster than 400 pixels per second over a path of at least 100 pixels.
Each swing is shown as a clip from $0.8s$ before to $0.6s$ after it, in shuffled order, and labelled as blocked, not blocked, or not an attack; swings labelled as not an attack are left out of the success rate.
In Bottle Handover, a pass succeeds when the robot takes the bottle from the walking person's hand.
\webref{rollouts}{Real-World Results}{for the rollouts of every method on every task, with each method's share of every outcome; \cref{fig:web_eval}(b) shows a snapshot.}

\noindent\textbf{Catch locations (\cref{fig:catch_heatmap,fig:catch_heatmap_all}).}
For a caught or partially caught throw, the arrival point is the plate's face centre at contact, from forward kinematics of the measured joints, with the ball's flight fitted under gravity and drag and anchored to the plate.
For a missed throw, it is where the flight, anchored by the thrower's distance, crosses the plane $43cm$ in front of the robot's base, the arrival plane of the simulator.
The points are projected into the head camera and drawn on one image, coloured by the outcome that dominates at each location.
\webref{stats}{ExoDyn Catches a Much More Diverse Set of Balls}{for the real-world throws themselves, played one after another; \cref{fig:web_stats} shows a snapshot.}

\noindent\textbf{Success against reach and speed (\cref{fig:speed_success}).}
The distance in \cref{fig:speed_success}(a) is the distance between a throw's arrival point and the plate's ready position, measured in the arrival plane, with one ready position for every method, the median plate centre at \ours's first control step.
The lightsaber's tip speed in \cref{fig:speed_success}(b) is the swing's peak tip speed in the head image, scaled by $2.74mm$ per pixel, the median ratio of 3D to 2D tip speed over 529 swings with a 3D track.
Both panels use five bins that hold equal numbers of throws or swings pooled over all methods.

\noindent\textbf{Speed and reach of caught throws (\cref{fig:speed_reach_dist}).}
The release speed is the speed of the fitted flight where it first rises through $15cm$ above the table, and the reach is the 3D distance between the plate centre at contact and at the ready position.

\subsection{Generated motion against held-out recordings}
\label{sec:supp_fidelity}

\Cref{tab:supp_fidelity} compares generated motion with held-out recordings.
For the ball, every fifth throw with a valid 3D fit is held out, 33 throws.
On release speed, elevation, release distance, arrival height, and arrival time, the generated throws are about as close to the held-out throws as the training throws are.
The model is trained on the augmented recordings, so its heading and lateral offset follow the augmented spread; against the augmented recordings, their distances are $0.64^\circ$ and $0.05m$, close to the noise floor.
For the lightsaber, every fifth $12s$ block of the recordings is held out.
Lightsaber 1, a first version of the swing model trained on recordings of two people, matches the held-out swings about as closely as the training swings do.
Lightsaber 2, trained on the $322s$ recording of one person and used to train the deployed Saber Defense policy, generates swings that are slower than the held-out ones, with a median tip speed of $1.31m/s$ against $1.70m/s$.
The comparison in \cref{sec:exp_sim2real} between a policy trained only on generated swings and one trained on the real training swings, which block $63.7\%$ and $63.9\%$ of the held-out real swings, uses Lightsaber 1 and an earlier version of the task with a different hit region, with 2{,}048 episodes of $8s$ for each policy.
\webref{generation}{Generating Scene Dynamics}{for generated motion, and the \websec{recordings}{\emph{Exogenous Motion Modeling}} section for recorded motion.}

\begin{table}[t]
  \caption{\textbf{Generated motion against held-out recordings.} Held-out median: the median of each statistic over the held-out recordings. Distance to held-out: how far the distribution of each statistic lies from its distribution over the held-out recordings, as a Wasserstein-1 distance in the statistic's units, for the training recordings, which set the noise floor, and for generated motion. Lightsaber 1 and 2 are the two versions of the swing model described in \cref{sec:supp_fidelity}. Please see the \websec{generation}{\emph{Generating Scene Dynamics}} and \websec{recordings}{\emph{Exogenous Motion Modeling}} sections of the project webpage for generated and recorded motion.}
  \label{tab:supp_fidelity}
  \centering
  \small
  \setlength{\tabcolsep}{4pt}
  \begin{tabular}{@{}lccc@{}}
    \toprule
    & Held-out & \multicolumn{2}{c}{Distance to held-out} \\
    \cmidrule(l){3-4}
    Statistic & median & Training & Generated \\
    \midrule
    \multicolumn{4}{@{}l}{\emph{Ball}} \\
    release speed (m/s) & 7.93 & 0.12 & 0.14 \\
    elevation (deg) & 32.6 & 0.68 & 0.84 \\
    release distance (m) & 5.02 & 0.08 & 0.11 \\
    arrival height (m) & 0.23 & 0.04 & 0.04 \\
    arrival time (s) & 0.80 & 0.018 & 0.017 \\
    heading (deg) & $-2.1$ & 0.65 & 4.22 \\
    lateral offset (m) & 0.10 & 0.04 & 0.39 \\
    \midrule
    \multicolumn{4}{@{}l}{\emph{Lightsaber 1}} \\
    tip speed (m/s) & 3.77 & 0.12 & 0.09 \\
    hand speed (m/s) & 1.28 & 0.04 & 0.08 \\
    blade angular speed (rad/s) & 3.94 & 0.10 & 0.14 \\
    blade elevation (rad) & 0.30 & 0.03 & 0.02 \\
    \midrule
    \multicolumn{4}{@{}l}{\emph{Lightsaber 2}} \\
    tip speed (m/s) & 1.70 & 0.21 & 0.36 \\
    hand speed (m/s) & 0.76 & 0.10 & 0.24 \\
    blade angular speed (rad/s) & 1.83 & 0.23 & 0.41 \\
    \bottomrule
  \end{tabular}
\end{table}

\section{Catch locations of every method}
\label{sec:suppl_catch_map}

\begin{figure}[t]
  \centering
  \includegraphics[width=0.75\linewidth]{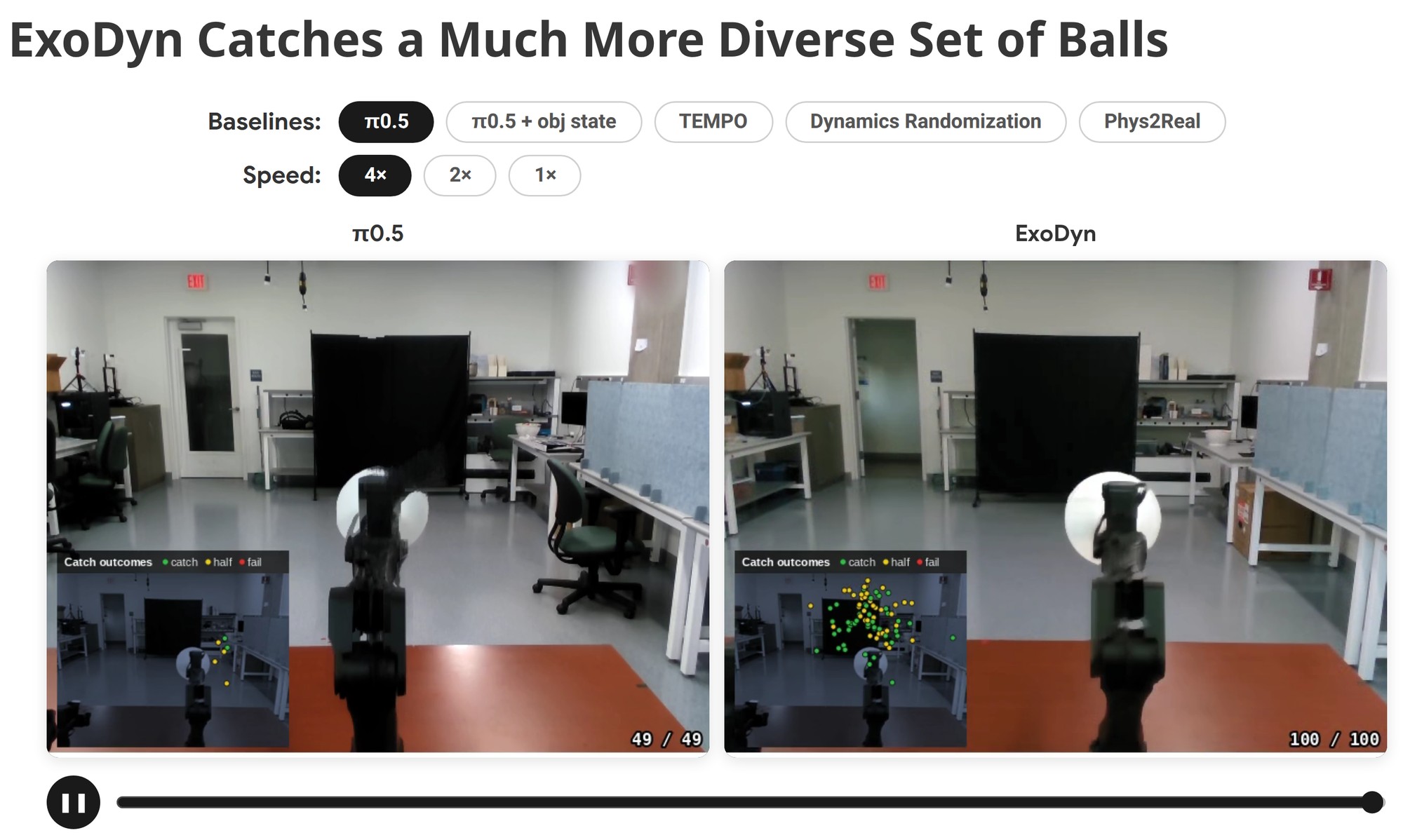}
  \caption{\textbf{Project webpage: catch diversity.} $\pi_{0.5}$'s real-world throws play next to \ours's, and the insets mark where each caught or half-caught throw arrived. After the last throw, \ours's catches cover a much wider area. Please see the \websec{stats}{\emph{ExoDyn Catches a Much More Diverse Set of Balls}} section of the project webpage for the videos of every baseline.}
  \label{fig:web_stats}
\end{figure}

\Cref{fig:catch_heatmap_all} extends \cref{fig:catch_heatmap} to every method in \cref{tab:main_results}.
\webref{stats}{ExoDyn Catches a Much More Diverse Set of Balls}{for each baseline's real-world throws played next to \ours's, one after another, with each caught or half-caught throw marked where it arrived; \cref{fig:web_stats} shows a snapshot.}

\section{Baselines}
\label{sec:supp_baselines}

\webref{rollouts}{Real-World Results}{for videos of every baseline on every task next to \ours; \cref{fig:web_eval}(b) shows a snapshot.}

\noindent\textbf{Teleoperated by a human expert.}
Please see the \websec{teleop}{\emph{Too Fast to Demonstrate: Try It Yourself}} section of the project webpage for an interactive game in which the reader catches real recorded throws by dragging the plate.
It is an easier version of the human expert's teleoperation, since the plate follows the pointer without delay.

\noindent\textbf{$\pi_{0.5}$.}
$\pi_{0.5}$~\cite{intelligence2025pi05} receives the head camera's image for Ball Catch and Saber Defense, and the head and two wrist cameras' images for Bottle Handover, each resized to $224 \times 224$ pixels, together with the joint state.
It outputs chunks of 16 joint-position changes at $30Hz$.
We fine-tune it from the released $\pi_{0.5}$ base model for 10k steps with batch size 128, AdamW, a cosine learning-rate schedule with a peak of $5 \times 10^{-5}$ after 1k warmup steps, and an EMA of 0.999.
At deployment, a new chunk is requested every 16 control steps; the median inference latency is 62 to $64ms$.

\noindent\textbf{$\pi_{0.5}$ + object state.}
This baseline adds the object's recent states as one token per history slot in the vision-language model's prefix, with a zero-initialized residual connection: 32 past 3D ball positions for Ball Catch, 8 past positions of the blade's emitter and tip for Saber Defense, and 8 past bounding boxes of the bottle in the image for Bottle Handover, each with its age and a valid flag.
It is trained with the same recipe as $\pi_{0.5}$; its median inference latency is 64 to $81ms$.

\noindent\textbf{TEMPO.}
TEMPO~\cite{feng2026tempo} is trained in two stages from the $\pi_{0.5}$ base model: first with a history of 6 frames at $0.33s$ intervals and temporal attention in every fourth layer of the vision encoder, for 10k steps; then with motion tokens from SAM2.1 over three memory frames and a history of the robot's recent actions, for 5k steps with batch size 128.
Its median inference latency is 115 to $117ms$.

\noindent\textbf{Dynamics Randomization.}
The object motion of Dynamics Randomization is drawn from hand-set ranges.
A throw is released 5 to $7m$ in front of the robot, up to $1m$ to the side and 0.5 to $1.5m$ high, aimed at a box in front of the plate, with a flight time of 0.6 to $1.2s$ and no drag.
A lightsaber attack is a straight-line wind-up of 0.4 to $1.0s$, a hold of up to $0.5s$, and a straight strike of 0.2 to $0.6s$.
A walk passes 0.35 to $0.6m$ in front of the robot, with the bottle 0.1 to $0.4m$ above the table, at 0.5 to $1.5m/s$.
The PD gains are randomized by $\pm 20\%$ and the observations are perturbed with noise.

\noindent\textbf{Phys2Real.}
Phys2Real~\cite{wang2026phys2real} adds one physical parameter $\theta$ to this simulator, randomized over a range: the ball's drag coefficient (0 to 0.06 per meter), the lightsaber's mass with its inertia (0.1 to $0.6kg$), or the bottle's mass (0.05 to $1.0kg$).
It is trained in three phases.
First, the policy receives the true $\theta$.
Second, it receives $\theta$ with Gaussian noise of 0.14 times the range, for 1{,}000 iterations.
Third, an ensemble of 10 MLPs is trained with a Gaussian negative log-likelihood to estimate $\theta$ from the last 10 observations.

\section{Ball Catch ablations}
\label{sec:supp_ball_ablations}

\begin{table}[!tbp]
  \begin{minipage}[t]{0.36\linewidth}
      \caption{\textbf{Input ablations on Ball Catch.} Catch rate (\%) in simulation, mean $\pm$ standard deviation over two seeds, for the number of past detections the actor receives.}
  \label{tab:ablation_input}
  \centering
  \providecommand{\std}[1]{\,{\scriptsize$\pm$#1}}
  \small
  \begin{tabular}{@{}lc@{}}
    \toprule
    Past detections & Sim \\
    \midrule
    1 & 57.1\std{2.7} \\
    8 & 72.8\std{1.6} \\
    32 & 72.5\std{4.3} \\
    \bottomrule
  \end{tabular}

  \end{minipage}\hfill
  \begin{minipage}[t]{0.6\linewidth}
      \caption{\textbf{Domain randomization ablations on Ball Catch.} \checkmark: randomized during training. Late pickup: the first detection arrives late in the flight; missed frames: detections are dropped; camera pose: the camera's pose differs from its calibration; command delay: the arm executes its targets late. Catch rate (\%) in simulation, mean $\pm$ standard deviation over two seeds.}
  \label{tab:ablation_dr}
  \centering
  \providecommand{\std}[1]{\,{\scriptsize$\pm$#1}}
  \small
  \setlength{\tabcolsep}{2pt}
  \begin{tabular}{@{}ccccc@{}}
    \toprule
    \multicolumn{3}{c}{Ball tracking} & Robot & \\
    \cmidrule(r){1-3} \cmidrule(lr){4-4}
    Late & Missed & Camera & Command & \\
    pickup & frames & pose & delay & Sim \\
    \midrule
    & & & \checkmark & 22.2\std{4.7} \\
    \midrule
    & \checkmark & \checkmark & \checkmark & 46.9\std{2.6} \\
    \checkmark & & \checkmark & \checkmark & 43.8\std{2.2} \\
    \checkmark & \checkmark & & \checkmark & 56.5\std{3.6} \\
    \checkmark & \checkmark & \checkmark & & 51.3\std{0.8} \\
    \midrule
    \checkmark & \checkmark & \checkmark & \checkmark & 58.8\std{1.9} \\
    \bottomrule
  \end{tabular}

  \end{minipage}
\end{table}

\Cref{tab:ablation_input,tab:ablation_dr} ablate the actor's input and randomization on Ball Catch.
The actor needs a history of detections: with one past detection, the catch rate drops from 72.5\% to 57.1\%.
Without randomizing how the ball is tracked, the late first detection, missed frames, and the camera's pose, the catch rate falls to 22.2\%.

\end{document}